\documentclass[preprint,12pt]{elsarticle}

\usepackage{iftex}
\ifPDFTeX
  \usepackage[T1]{fontenc}
  \usepackage[utf8]{inputenc}
  \usepackage{textcomp}
\else
  \usepackage{fontspec}
\fi

\usepackage{amsmath}
\usepackage{amssymb}
\ifPDFTeX\else
  \usepackage{unicode-math}
\fi
\usepackage{booktabs}
\usepackage{array}
\usepackage{caption}
\usepackage{ragged2e}
\usepackage{url}
\usepackage{table_style}
\usepackage{graphicx}
\usepackage{algorithm}
\usepackage{algpseudocode}
\graphicspath{{figures/}}
\usepackage{adjustbox}
\usepackage{multirow}
\usepackage{makecell}

\journal{}

\usepackage{xurl}

\begin{document}

\begin{frontmatter}

\title{A causal residual-state correction framework for industrial time-series forecasting: Coordinating observation feedback and
operating-state constraints}

\author[label1]{Jiaqi Bian}
\ead{2024006672@yangtzeu.edu.cn}
\author[label2]{Jian Zou\corref{cor1}}
\ead{zoujian@yangtzeu.edu.cn}
\author[label1]{Yanjiaxin Ding}
\ead{2025001201@yangtzeu.edu.cn}
\author[label2]{Tao Zhang}
\ead{tzhang@yangtzeu.edu.cn}
\author[label2]{Jiahe Hu}
\ead{hujiahe.stu@yangtzeu.edu.cn}
\author[label2]{Xiao Li}
\ead{2025007418@yangtzeu.edu.cn}

\cortext[cor1]{Corresponding author}

\affiliation[label1]{organization={School of Future Technology},
            addressline={Yangtze University},
            city={Jingzhou},
            postcode={434020},
            state={Hubei},
            country={China}}
\affiliation[label2]{organization={School of Information and Mathematics},
            addressline={Yangtze University},
            city={Jingzhou},
            postcode={434020},
            state={Hubei},
            country={China}}

\begin{abstract}
Industrial forecasting models may exhibit persistent
errors as operating conditions evolve, while the
feedback needed for correction becomes available
only after forecast issuance.
We propose a causal residual-state correction (CRSC)
framework that separates residual estimation from
correction-strength selection without retraining
the baseline forecaster.
Newly available observations are matched with archived
forecast references to estimate residual offsets
through a common estimator interface.
Correction strength is adapted by evaluating the
realized losses of archived candidate forecasts
under their original operating-state constraints.
Experiments on oil-well production and wind-power
forecasting demonstrate improvements in forecasting
accuracy across different baseline forecasters and
forecast horizons.
Comparative experiments reveal the interplay between
residual estimation and correction strength, while
future-label counterfactual tests support the
temporal non-anticipativity of the implemented
procedure.
CRSC provides a lightweight approach to industrial
forecast correction by coordinating observation
feedback, correction decisions, and operating-state
information.
\end{abstract}


\end{frontmatter}

\section{Introduction}\label{introduction}

Time-series forecasting plays an important role in
operational planning and decision-making in industrial
systems. In hydrocarbon production, forecasts support
reservoir development and production adjustments
\cite{cao2022hydrocarbon,zheng2026tkan,yang2026sigkan}, while wind-power forecasts
inform power-system scheduling and reserve allocation
\cite{terren2026renewable}.
Recent advances in data-driven forecasting have
improved the modeling of complex temporal and
spatiotemporal relationships in industrial systems
\cite{oikonomou2025industrial,wang2025ultrashort}.
However, forecasting models developed from historical
data may exhibit persistent errors as operating
conditions evolve or when the learned relationships
do not adequately represent the underlying system
\cite{gama2014survey,wen2026environment}.
Newly available observations provide an opportunity
to compensate for such errors and improve subsequent
forecasts without retraining the baseline forecaster.

As new observations become available, discrepancies
between observed values and previously issued forecasts
provide feedback for subsequent predictions.
For a given forecast horizon, the corresponding
prediction error cannot be evaluated before the target
time is reached \cite{zhao2025proactive}.
In industrial systems, observations may become available
after their target times or be temporarily unavailable,
introducing additional feedback delays or gaps.
Delayed feedback poses a challenge for online learning
and adaptation \cite{joulani2013delayed}.
The use of historical prediction errors for forecast
correction therefore depends on both their informative
content and their temporal availability.

Forecast post-processing provides an established
approach to improving predictions after their initial
generation.
Statistical post-processing has been extensively studied
in operational weather forecasting, with methods ranging
from bias correction to probabilistic calibration
\cite{vannitsem2021statistical}.
Kalman filtering (KF) provides a recursive mechanism for
incorporating newly available observations through
state prediction and measurement updates
\cite{kalman1960}.
It has been used to estimate forecast biases in
numerical weather prediction
\cite{dellemonache2011kalman}
and to correct real-time water-level forecasts
\cite{shen2015water}.
More recent applications include neural-network-based
temperature prediction \cite{inoue2024temperature},
adaptive electricity load forecasting
\cite{de2024adaptive},
and online adaptive modeling for fracturing-pressure
prediction \cite{zhang2026enkf}.

Online adaptation offers another approach to
maintaining forecast accuracy under changing data
distributions.
Kim et al.~adapt pretrained forecasters through gated
calibration modules using partially observed ground
truth \cite{kim2025tafas}, while Lee et al.~combine
a fixed foundation model with a lightweight auxiliary
forecaster trained online \cite{lee2025elf}.
To address delayed feedback, Li et al.~use delayed
prediction residuals and historical drift patterns
to regulate the magnitude of model parameter updates
\cite{li2026beyond}.
In renewable energy forecasting, Cao et al.~investigate
online feature extraction for probabilistic wind-power
prediction \cite{cao2026windonline}, while Wang et al.~
combine weather-pattern experts with lightweight online
adaptation to address concept drift and delayed
supervision in photovoltaic power forecasting
\cite{wang2026adapting}.

Historical prediction errors can also be used directly
to improve subsequent forecasts.
Ilhan et al.~incorporate past prediction residuals
as additional features in nonlinear online prediction
\cite{ilhan2024residual}.
For wind-power forecasting, Zhu et al.~combine
echo state networks with transfer-learning-based
error compensation \cite{zhu2025wind}.
Wang et al.~employ an exponentially weighted moving
average (EWMA) corrector for dynamic error compensation
in non-stationary wind-speed forecasting
\cite{wang2026causal}.
Liang et al.~combine lightweight input adjustments
with output residual correction while keeping the
underlying forecasting model fixed
\cite{liang2026delta}.
Yang et al.~propose Error Feedback Calibration (EFC),
which uses revealed errors from overlapping forecasts
to estimate residual corrections and regulates their
strength through temporal out-of-sample validation
\cite{yang2026look}.

Industrial forecasting also requires consideration
of the physical and operating conditions governing
the predicted quantities.
Previous studies have incorporated engineering
parameters into attention-based models for
multi-horizon hydrocarbon production forecasting
\cite{chang2023physics} and integrated turbine power
characteristics into wind-power prediction through
distributional constraints and physics-informed
model structures
\cite{gao2025physics,gijon2026physics}.
In operational settings, some output constraints
can be determined directly from the operating
information available at forecast issuance.
Applying these constraints during post-processing
restricts forecast outputs to an admissible range
independently of the underlying forecasting architecture.

Industrial forecast correction involves two related
but distinct tasks: estimating residual offsets from
available observations and determining how much of
the estimated correction should be applied.
The latter is particularly important when operating-state
constraints alter the relationship between correction
magnitude and forecasting loss.
In such cases, the effectiveness of a correction is
best assessed using the resulting constrained forecast.
This motivates an online correction framework that
coordinates residual estimation, feedback-based
strength selection, and output constraints while
respecting the temporal availability of observations.

We propose a causal residual-state correction (CRSC)
framework for industrial time-series forecasting.
CRSC integrates residual estimation, correction-strength
selection, and operating-state constraint projection
into a unified post-processing procedure without
retraining the baseline forecaster.
Newly available observations are matched with archived
forecast references to estimate residual offsets
through a common estimator interface.
The correction strength follows either a fixed policy
or an adaptive policy based on historical forecasting
performance.
In adaptive mode, candidate forecasts are projected
under the operating-state constraints known at issuance
and archived for subsequent evaluation.
As matching observations become available, CRSC
evaluates the archived candidates against the constrained
baseline using excess squared losses and selects the
correction strength according to the accumulated risk
estimates.
The same issue-time constraint mapping governs baseline,
candidate, and corrected forecasts.
Causality in this framework refers to temporal
non-anticipativity: each forecast depends only on
information available at its issue time.

The main contributions of this study are summarized
as follows:

\begin{enumerate}
    \item We establish a model-agnostic framework for
    online residual correction that organizes historical
    forecast records and observation feedback according
    to their temporal availability.
    A common residual-estimation interface supports
    interchangeable estimators while preserving temporal
    non-anticipativity under the prescribed information
    and initialization rules.

    \item We develop a constraint-aware adaptive
    correction mechanism that separates residual
    estimation from correction-strength selection.
    By evaluating archived constrained candidate
    forecasts relative to the constrained baseline,
    the mechanism incorporates operating-state
    constraints into feedback-based correction
    decisions.

    \item We evaluate CRSC on oil-well production and
    wind-turbine power forecasting using three baseline
    forecasters and multiple forecast horizons,
    demonstrating improvements in aggregate forecasting
    accuracy in both applications.
    Extended experiments compare residual estimators
    and correction strategies, examine the effects of
    operating-state constraints, and assess sensitivity
    to additional feedback delays and missing feedback
    in selected configurations.
    Computational assessments and future-label
    counterfactual tests further examine the online
    efficiency and temporal non-anticipativity of
    the implemented correction procedure.
\end{enumerate}

The remainder of this paper is organized as follows.
Section~\ref{causal-residual-correction-framework} presents the CRSC framework and its online
forecasting procedure.
Section~\ref{experimental-design} describes the experimental design, and
Section~\ref{results} reports the experimental results.
Section~\ref{discussion} discusses the findings and limitations,
followed by the conclusions in Section~\ref{conclusions}.

\section{Causal Residual-State Correction Framework}
\label{causal-residual-correction-framework}

\subsection{Framework Overview and Non-anticipativity}
\label{subsec:framework-overview}

\begin{figure}[h]
    \centering
    \includegraphics[width=\linewidth]{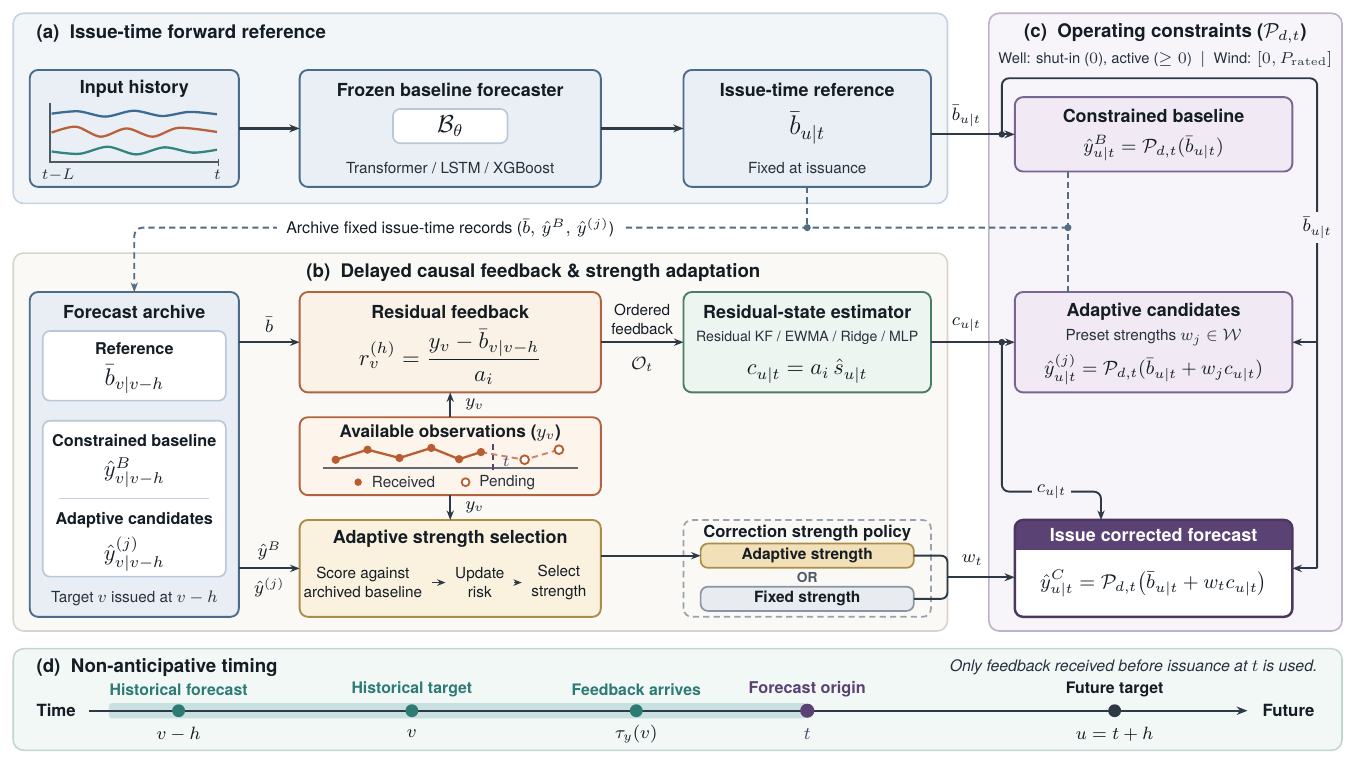}
    \caption{Overview of the CRSC framework. (a) Issue-time forward reference: generation of forecast references from a frozen baseline forecaster. (b) Delayed causal feedback and strength adaptation: residual estimation and correction-strength selection
using available observation feedback. (c) Operating constraints: projection of baseline, candidate, and corrected forecasts under constraints known at issuance. (d) Non-anticipative timing: temporal relationship between forecast issuance and observation availability. Dashed arrows indicate the archiving of forecast records fixed at issuance.}
    \label{fig:framework}
\end{figure}

The proposed CRSC framework coordinates baseline forecasts, observation
feedback, and operating-state information within a
unified online post-processing procedure
(Fig.~\ref{fig:framework}).
It separates residual-state estimation, correction-strength
selection, and operating-state constraint projection,
allowing different residual estimators to operate through
a common feedback interface without retraining the
baseline forecaster.
Each forecasting stream is indexed by $(i,m,d,h)$,
where $i$ denotes the time series, $m$ the baseline
forecaster, $d$ the operating scenario, and $h>0$
the forecast horizon.
Forecast archives and online states are maintained
separately for each stream and fitted forecaster instance.
Stream indices are omitted where no ambiguity arises.

Let $t$ denote the forecast origin, $u=t+h$ the
target time, and $\mathcal F_t$ the $\sigma$-algebra
generated by the information available immediately
before forecast issuance, including input features,
archived forecasts, received observations, known
operating states, and admissible initialization
information.
The baseline forecaster $\mathcal B_\theta$ generates
$b_{u\mid t}$ with its parameters $\theta$ fixed
during online correction.
A prespecified issue-time mapping $\mathcal A_{d,t}$
produces the forecast reference
$\bar b_{u\mid t}=\mathcal A_{d,t}(b_{u\mid t})$,
expressed in the original target units.

Let $\mathcal O_t$ denote the available residual
feedback sequence defined in
Section~\ref{subsec:feedback-timing}.
The residual-estimation interface is expressed as
\begin{equation}
\widehat s_{u\mid t}
=
\mathcal E_{\phi}
\left(u,t,\mathcal O_t;\mathcal S_0\right),
\label{eq:residual-estimator-interface}
\end{equation}
where $\phi$ specifies the estimator configuration
and update rules, and $\mathcal S_0$ contains its
initial states, fitted parameters, and other
initialization records, as applicable.
The estimate $\widehat s_{u\mid t}$ represents
a normalized residual offset without requiring
a particular estimation architecture.
The corresponding correction is
$c_{u\mid t}=a_i\widehat s_{u\mid t}$,
where $a_i>0$ is a training-derived residual scale.

The correction strength $w_t\in[0,1]$ can be fixed
or adapted using historical feedback.
An operating-state constraint mapping
$\mathcal P_{d,t}$ restricts the forecast output.
The baseline and corrected forecasts are defined as
\begin{equation}
\begin{aligned}
\widehat y^B_{u\mid t}
&=\mathcal P_{d,t}(\bar b_{u\mid t}),\\
\widehat y^C_{u\mid t}
&=\mathcal P_{d,t}
\left(\bar b_{u\mid t}+w_t c_{u\mid t}\right).
\end{aligned}
\label{eq:corrected-forecast}
\end{equation}
Setting $w_t=0$ recovers the constrained baseline
forecast.

Temporal non-anticipativity requires
$\widehat y^C_{u\mid t}$ to be $\mathcal F_t$-measurable.
Provided that model configurations, initialization,
and online updates respect the information availability
requirements, the forecast reference $\bar b_{u\mid t}$,
correction $c_{u\mid t}$, and strength $w_t$ are
$\mathcal F_t$-measurable.
The constraint projection is likewise determined by
$\mathcal F_t$-measurable operating information and
prespecified rules.
Consequently, the corrected forecast in
Eq.~\eqref{eq:corrected-forecast} satisfies temporal
non-anticipativity through measurable composition.
Here, causality refers to temporal non-anticipativity
rather than causal-effect identification.

\subsection{Residual Feedback and Observation Availability}
\label{subsec:feedback-timing}

For a fixed forecast horizon $h$, residual feedback
is constructed by matching an observed target with
the forecast reference archived at its forecast origin.
Let $v$ denote a historical target time and
$\tau_y(v)\geq v$ the time at which its observation
$y_v$ becomes available.
The feedback residual and its normalized counterpart
are defined as
\begin{equation}
e_v^{(h)}=y_v-\bar b_{v\mid v-h},
\qquad
r_v^{(h)}=\frac{e_v^{(h)}}{a_i},
\label{eq:feedback-residual}
\end{equation}
where the archived reference $\bar b_{v\mid v-h}$
remains unchanged after issuance.
Residual feedback is thus defined relative to the
original forecast reference rather than the
corrected forecast.

A feedback event is eligible for residual estimation
when its target observation has arrived and a valid
matching forecast reference exists.
Let $\mathcal V_h(t)$ denote the set of target times
with such feedback available to the online procedure
by forecast issuance at $t$.
The ordered feedback sequence is defined as
\begin{equation}
\mathcal O_t
=\operatorname{sort}_{(\tau_y(v),v)}
\big\{
(v,\tau_y(v),r_v^{(h)}):
v\in\mathcal V_h(t)
\big\}.
\label{eq:feedback-sequence}
\end{equation}
Feedback is ordered by availability time, with
target time used to break ties among simultaneously
available observations.
Only newly available and previously unprocessed
events are used for online updates.
Feedback already incorporated into the estimator
initialization is not processed again.

The forecast horizon $h$ and observation delay
$\tau_y(v)-v$ represent distinct temporal quantities.
For a forecast issued at $v-h$, the elapsed time
until the corresponding observation becomes available
is $h+\tau_y(v)-v$.
When observation arrival and forecast issuance share
a timestamp, only observations available before
issuance are included.
Eligible feedback is processed before issuing the
new forecast.

\subsection{Residual-State Estimation}
\label{subsec:kalman-recursion}

Scalar KF serves as the primary
residual-estimation implementation of CRSC, while
EWMA provides a simpler recursive implementation
based on exponential smoothing
\cite{hyndman2021forecasting}.
All implementations use the common feedback
sequence $\mathcal O_t$ defined in
Eq.~\eqref{eq:feedback-sequence}.

For residual KF, we adopt a scalar local-level
state-space model \cite{durbin2012state}.
Let $\gamma_q$ denote the time associated with
recursion step $q$, and let
$\Delta_q=\gamma_q-\gamma_{q-1}\geq 0$
be the elapsed time between consecutive steps.
For a step triggered by newly available feedback
with target time $v$, we set
$\gamma_q=\tau_y(v)$ and $r_q=r_v^{(h)}$.
The recursion also includes prediction-only steps
when no residual measurement is available.

The normalized residual state $s_q$ and its
measurement $r_q$, when available, are modeled as
\begin{equation}
\begin{aligned}
s_q &= s_{q-1}+\omega_q,
& \omega_q &\sim\mathcal N(0,\Delta_q Q),\\
r_q &= s_q+\eta_q,
& \eta_q &\sim\mathcal N(0,R),
\end{aligned}
\label{eq:residual-state-model}
\end{equation}
where $Q\geq 0$ is the process-noise variance
per unit time and $R>0$ is the measurement-noise
variance, both defined on the normalized residual
scale.
The process and measurement noises are assumed
to be mutually independent, independent across
recursion steps, and independent of the initial state.

The state evolves along the feedback-availability
timeline rather than the original target timeline.
Delayed residuals are treated as measurement proxies
for the current residual state upon arrival, avoiding
the reconstruction of past states.
This is a modeling approximation for online residual
estimation rather than an explicit delayed-measurement
state-space model.
Simultaneously available observations are processed
with zero elapsed time between successive updates.

Let $\widehat s_q^-$ and $P_q^-$ denote the prior
state mean and variance, and let
$\widehat s_q^+$ and $P_q^+$ denote the corresponding
posterior quantities.
The prediction step is
\begin{equation}
\widehat s_q^-=\widehat s_{q-1}^+,
\qquad
P_q^-=P_{q-1}^++\Delta_q Q.
\label{eq:kf-prediction}
\end{equation}

When a residual measurement is available, the
innovation, Kalman gain, and posterior update are
computed as
\begin{equation}
\begin{aligned}
\nu_q &= r_q-\widehat s_q^-,
& S_q &= P_q^-+R,\\
K_q &= \frac{P_q^-}{S_q},
& \widehat s_q^+ &= \widehat s_q^-+K_q\nu_q,\\
P_q^+ &= (1-K_q)^2P_q^-+K_q^2R.
\end{aligned}
\label{eq:kf-update}
\end{equation}
Here, $\nu_q$ is the innovation, $S_q$ its variance,
and $K_q$ the Kalman gain.
The posterior covariance uses the Joseph-form
update for numerical stability
\cite{simon2006optimal}.
At prediction-only steps,
$\widehat s_q^+=\widehat s_q^-$ and
$P_q^+=P_q^-$.

Let $q(t)$ denote the last recursion step completed
by forecast issuance, including the prediction-only
advance to $t$ when necessary.
Under the local-level model, future state increments
have zero conditional mean.
The residual-state estimate and correction are
therefore given by
\begin{equation}
\widehat s_{u\mid t}=\widehat s_{q(t)}^+,
\qquad
c_{u\mid t}=a_i\widehat s_{u\mid t}.
\label{eq:residual-state-forecast}
\end{equation}
The noise parameters $Q$ and $R$ remain fixed
during online evaluation, while the state estimate
and its associated variance evolve.

EWMA provides a simpler recursive implementation
without an explicit stochastic state-space model.
Let $\widetilde s$ denote its current residual estimate.
Upon the arrival of a valid normalized residual
$r_v^{(h)}$, the estimate is updated as
\begin{equation}
\widetilde s
\leftarrow
(1-\alpha)\widetilde s+\alpha r_v^{(h)}.
\label{eq:ewma-update}
\end{equation}
Here, $\alpha\in(0,1]$ is a prespecified smoothing
coefficient.
The estimate remains unchanged in the absence of
new feedback, with $\widehat s_{u\mid t}=\widetilde s$
at forecast issuance.

Learning-based estimators provide an alternative
by mapping recent residual histories to forecast
offset estimates \cite{ilhan2024residual}.
Let $\boldsymbol r_t^{(L)}$ denote the $L$ most
recent available normalized residuals, ordered
from newest to oldest and zero-padded at the end
when necessary.
The residual estimate is expressed as
\begin{equation}
\widehat s_{u\mid t}
=
g_{\boldsymbol\psi_t}
\left(\boldsymbol r_t^{(L)}\right),
\label{eq:learning-residual-estimator}
\end{equation}
where $g_{\boldsymbol\psi_t}$ is a regression model
with fitted parameters $\boldsymbol\psi_t$.
Each training pair consists of the residual-history
input $\boldsymbol r_{v-h}^{(L)}$ recorded at the
historical forecast origin and the corresponding
normalized residual $r_v^{(h)}$.
A pair becomes eligible for fitting only after
its target observation becomes available.
Frozen ridge regression and multilayer perceptron
(MLP) estimators retain their fitted parameters,
whereas rolling ridge regression permits online
refitting according to a prespecified schedule.

All implementations provide the same output form
$\widehat s_{u\mid t}$ to the subsequent correction
modules.
Identity correction corresponds to
$\widehat s_{u\mid t}=0$.
Estimator configurations and fitting policies are
specified in
Section~\ref{model-training-and-parameter-selection},
with initialization procedures described in
Section~\ref{online-evaluation-protocol}.

\subsection{Feedback-Adaptive Correction Strength}
\label{subsec:adaptive-strength}

Residual estimation and correction application are
treated as separate operations in CRSC.
An estimated residual offset does not necessarily
improve forecasting accuracy when applied in full,
particularly under changing operating conditions.
Related to the principle of online prediction with
expert advice \cite{cesa2006prediction}, we evaluate
different correction strengths as alternative
forecasting strategies using their realized
historical losses.
This feedback-adaptive mechanism regulates the
correction magnitude independently of the internal
update mechanism of the residual estimator.

Let $\mathcal W=\{w_j\}_{j=0}^{J-1}$ denote a fixed
set of candidate strengths, where
$0=w_0<\cdots<w_{J-1}\leq 1$.
At each forecast origin $t$, the candidate forecasts
are constructed as
\begin{equation}
\widehat y^{(j)}_{u\mid t}
=\mathcal P_{d,t}
\left(\bar b_{u\mid t}+w_j c_{u\mid t}\right),
\quad j=0,\ldots,J-1.
\label{eq:strength-candidates}
\end{equation}
All candidates share the same forecast reference,
residual estimate, and issue-time constraints.
Their values are archived at issuance and retained
unchanged for subsequent loss evaluation.

Let $p$ index feedback events eligible for risk
updating, following the order defined in
Section~\ref{subsec:feedback-timing}.
In addition to a valid residual feedback event,
risk updating requires the corresponding archived
baseline and all candidate forecasts.
Let $v_p$ denote the historical target time and
$t_p=v_p-h$ its forecast origin.
The normalized excess squared loss and its
exponentially weighted risk statistic are defined as
\begin{equation}
\begin{aligned}
z_{p,j}
={}&\frac{1}{a_i^2}
\Big[
\big(y_{v_p}-\widehat y^{(j)}_{v_p\mid t_p}\big)^2-
\big(y_{v_p}-\widehat y^B_{v_p\mid t_p}\big)^2
\Big],\\
G_{p,j}
={}&\beta_d G_{p-1,j}
+(1-\beta_d)z_{p,j}.
\end{aligned}
\label{eq:strength-risk}
\end{equation}
Here, $\beta_d=2^{-1/H_d}$ is the decay factor,
with half-life $H_d>0$ measured in eligible
risk-update events.
A negative $G_{p,j}$ indicates a lower historical
exponentially weighted squared loss for candidate
$j$ relative to the constrained baseline, as
represented by the risk statistics.
These statistics are maintained separately for each
residual estimator and forecasting stream and remain
unchanged between eligible updates.

Let $p(t)$ denote the number of eligible risk-update
events processed since initialization and before
forecast issuance.
The correction strength is selected according to
\begin{equation}
\begin{aligned}
j_t^\star
&=\min\left\{
j\in\{0,\ldots,J-1\}:\,
G_{p(t),j}
\leq
\min_{0\leq k<J}G_{p(t),k}
+\epsilon_G
\right\},\\
w_t&=w_{j_t^\star},
\end{aligned}
\label{eq:strength-selection}
\end{equation}
where $\epsilon_G\geq 0$ is a prescribed numerical
tolerance.
This rule favors the smallest strength among
candidates within the tolerance of the minimum risk.
The initial statistics $G_{0,j}$ and selection
tolerance are specified in the experimental setup.

The zero-strength candidate coincides with the
constrained baseline, yielding $z_{p,0}=0$.
With $G_{0,0}=0$, its risk statistic remains
$G_{p,0}=0$ throughout online operation.
This allows correction to be withheld when the
historical risk statistics do not sufficiently
favor a nonzero strength.
However, historical risk minimization does not
guarantee improvement for subsequent forecasts.

\subsection{Operating-State Constraint Projection}
\label{subsec:constraint-projection}

Let $\xi_{d,t}$ denote the operating-state
information available at forecast issuance and
$\rho_d$ the prespecified scenario-specific
constraint rules.
Together, they define an admissible output set
$\mathcal C_{d,t}=\mathcal C(\xi_{d,t},\rho_d)$.

For the scalar forecasting tasks considered here,
$\mathcal C_{d,t}$ is a nonempty closed interval
$[\underline y_{d,t},\overline y_{d,t}]$,
possibly unbounded.
The projection onto this interval is defined as
\begin{equation}
\begin{aligned}
\mathcal P_{d,t}(z)
&=\underset{x\in\mathcal C_{d,t}}{\arg\min}
  \,(x-z)^2\\
&=\min\left\{
  \overline y_{d,t},
  \max\left\{\underline y_{d,t},z\right\}
  \right\}.
\end{aligned}
\label{eq:constraint-projection}
\end{equation}
The projection is uniquely defined for the
specified feasible set \cite{boyd2004convex}.

In oil-production forecasting, the issue-time
shut-in rule assigns $\mathcal C_{d,t}=\{0\}$
when the well is recorded as shut in at issuance.
Otherwise, including cases with unknown operating
status, $\mathcal C_{d,t}=[0,+\infty)$.
The zero-output rule assumes continued shut-in
status over the forecast horizon rather than
knowledge of the actual target-time operating state.

For wind-power forecasting, the admissible set is
$\mathcal C_{d,t}=[0,P_{\mathrm{rated}}]$,
where $P_{\mathrm{rated}}$ is the turbine's
rated power.

The reference mapping $\mathcal A_{d,t}$ determines
the reference used for residual feedback, whereas
$\mathcal P_{d,t}$ enforces output constraints on
the baseline and all correction-strength candidates.
The scenario-specific implementations of these
mappings are described in
Section~\ref{online-evaluation-protocol}.

\subsection{Online Forecasting Procedure}
\label{subsec:online-procedure}

Algorithm~\ref{alg:crsc-online} summarizes the
online execution of CRSC.
For each forecasting stream, newly available
feedback is processed to update the residual
estimator and, when applicable, the candidate
risk statistics.
The baseline forecaster remains fixed, while
the estimator follows its prescribed update rules.

The archived records include the forecast reference,
the constrained baseline, candidate forecasts when
adaptive strength is enabled, and any issue-time
inputs required for subsequent estimator updates.
The procedure thus implements the temporal
non-anticipativity requirement established in
Section~\ref{subsec:framework-overview}.

\begin{algorithm}[!htbp]
\caption{Online Forecasting with CRSC}
\label{alg:crsc-online}
\begin{algorithmic}[1]
\Require Frozen forecaster $\mathcal B_\theta$,
         residual estimator $\mathcal E_\phi$,
         reference mapping $\mathcal A_{d,t}$,
         constraint rules $\rho_d$,
         strength policy, and initialized states
\Ensure Corrected forecasts $\widehat y^C_{u\mid t}$

\For{each forecast origin $t$, with $u=t+h$}
    \For{each newly available, unprocessed
          $(v,\tau_y(v),r_v^{(h)})$ in $\mathcal O_t$}
        \State Update the estimator using the event and required records
        \If{adaptive strength and complete archived candidate records}
            \State Increment $p$ and update $G_{p,j}$
                   via Eq.~\eqref{eq:strength-risk}
        \EndIf
        \State Mark the event as processed
    \EndFor
    \State Advance the estimator to $t$, if required
    \State Generate $b_{u\mid t}$ and map it to $\bar b_{u\mid t}$
    \State Estimate $\widehat s_{u\mid t}$ and compute
           $c_{u\mid t}=a_i\widehat s_{u\mid t}$
    \State Construct $\mathcal P_{d,t}$ from $\xi_{d,t}$ and $\rho_d$
    \If{adaptive strength}
        \State Generate candidates via Eq.~\eqref{eq:strength-candidates}
        \State Select $w_t$ via Eq.~\eqref{eq:strength-selection}
    \Else
        \State $w_t\gets w_{\mathrm{fixed}}$
    \EndIf
    \State Compute $\widehat y^B_{u\mid t}$ and issue
           $\widehat y^C_{u\mid t}$ via Eq.~\eqref{eq:corrected-forecast}
    \State Archive the reference, baseline, candidates (if any),
           and required estimator records
\EndFor
\end{algorithmic}
\end{algorithm}

\section{Experimental Design}
\label{experimental-design}

\subsection{Datasets and Forecasting Tasks}
\label{datasets-and-forecasting-tasks}

We evaluated CRSC on two industrial forecasting tasks:
oil-well production forecasting and wind-power forecasting.
We used Transformer, LSTM, and XGBoost as baseline
forecasters, representing self-attention networks,
recurrent neural networks, and gradient-boosted trees,
respectively \cite{vaswani2017attention,hochreiter1997lstm,chen2016xgboost}.
CRSC was applied to their forecasts with the baseline
model parameters kept fixed.

For oil-production forecasting, we used daily production
data released by Equinor for four Volve wells: F-1 C,
F-11, F-12, and F-14 \cite{equinor2018volve}.
The forecasting task was to predict daily oil production
at horizons of 1, 7, and 14 calendar days using a
30-day input window. The nine input channels comprised
historical oil production, operating state, daily
on-stream duration (hours), tubing differential pressure,
wellhead pressure, choke differential pressure, choke
opening, downhole pressure, and downhole temperature.
The corresponding dataset fields are listed in
Table~\ref{tab:appendix-a-volve-fields} of ~\ref{appA}.

For wind-power forecasting, we used SCADA data recorded
at 10-minute intervals from turbines T01, T11, and T21
at the Hill of Towie wind farm \cite{clerc2025hill}.
The prediction target was active power clipped to
$[0,2300]$ kW, with forecast horizons of 10 minutes
and 1 hour and an input window of 72 samples (12 hours).
The 12 input channels comprised historical active power,
wind speed, generator and main-shaft rotational speeds,
three blade pitch angles, nacelle azimuth, ambient
temperature, and the durations of the running, ready,
and fault states within each sampling interval.
A sensitivity analysis using raw active power as the
evaluation target is provided in Appendix~B.

\subsection{Data Preprocessing and Chronological Splits}
\label{data-preprocessing-and-chronological-splits}

Both datasets were maintained on complete regular time
grids. Missing input values were forward-filled, with
leading missing values imputed using training-period
medians. For each training split, including each
cross-validation fold, imputation medians and
feature-scaling parameters were estimated exclusively
from observed training data. Forward filling at each
forecast origin used only observations available by
that time. Missing target values were not imputed.

\begin{figure}[htbp]
\centering
\includegraphics[width=0.90\linewidth]{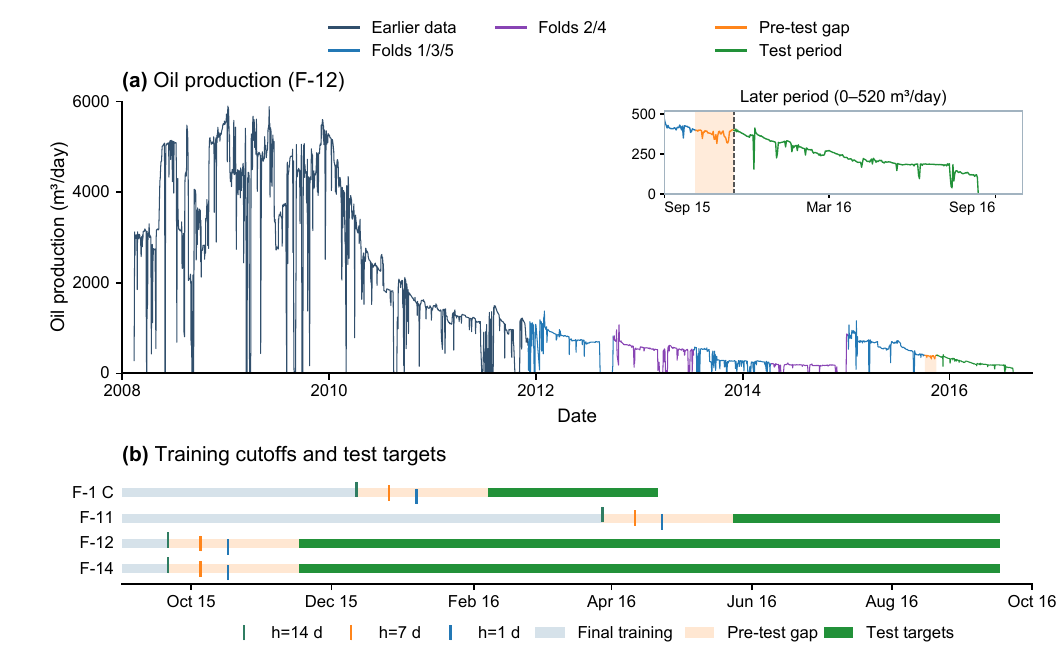}
\caption{Chronological split of the oil-well data.
(a) Daily oil production and data split for well
F-12, with an inset of the later low-production
period. (b) Training cutoffs and test intervals
for the four wells at different forecast horizons.}
\label{fig:2}
\end{figure}

For the Volve dataset (Fig.~\ref{fig:2}), the
chronologically last 10\% of valid target observations
for each well constituted the test set, with
$u_{\mathrm{test}}$ denoting its first target date.
For each forecast horizon $h$, the first test forecast
origin was $t_0=u_{\mathrm{test}}-h$, and the final
training cutoff was set to $t_0-h-29$ calendar days,
equivalently $2h+29$ days before $u_{\mathrm{test}}$.
This temporal separation accommodated the forecast
horizon and the 30-day residual-state warm-up
described in Section~\ref{online-evaluation-protocol}.
Data up to and including this cutoff formed the
development set for five-fold expanding-window
cross-validation.

Within the development set, the latter half of the
valid target observations was divided into five
consecutive validation intervals containing approximately
equal numbers of observations. Each fold used an
expanding training window with a cutoff $2h+29$
calendar days before the first validation date,
following the same temporal separation rule.
All model--horizon combinations were evaluated on
the same 804 well--target-date pairs during testing.

\begin{figure}[htbp]
\centering
\includegraphics[width=0.90\linewidth]{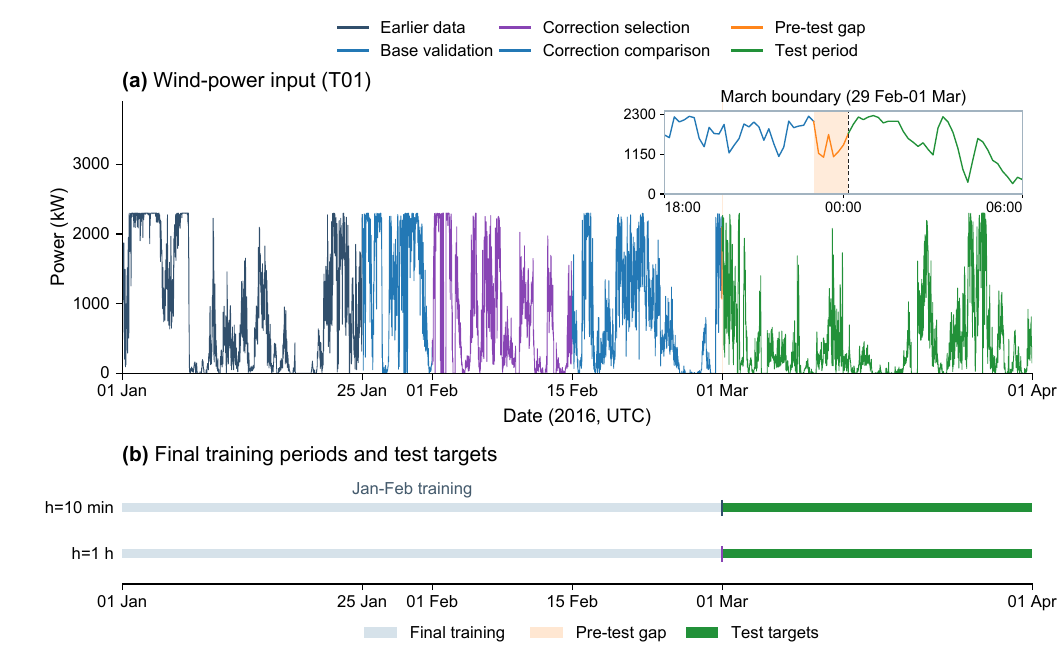}
\caption{Chronological split of the wind-turbine data.
(a) Historical power input for turbine T01, with
an inset of the February--March boundary.
(b) Final training and test intervals for the
two forecast horizons, shared by all three turbines.}
\label{fig:3}
\end{figure}

For the wind-power dataset (Fig.~\ref{fig:3}),
baseline forecasters were validated over
25--31 January 2016, with the training-target cutoff
preceding the start of validation by the corresponding
forecast horizon. Residual-correction parameters were
selected over 1--14 February, followed by an evaluation
of corrected forecasts over 15--29 February.

The final test set comprised target observations from
00:10 UTC on 1 March to 23:50 UTC on 31 March 2016.
Accordingly, the first test forecast origins were
00:00 UTC on 1 March for the 10-min horizon and
23:10 UTC on 29 February for the 1-h horizon.
The observation at 00:00 UTC on 1 March was used
only as an input to forecasts issued at or after
that time and was excluded from evaluation and
residual-state updates.

\subsection{Model Training and Parameter Selection}
\label{model-training-and-parameter-selection}

For Volve, baseline forecasters predicted daily oil
production increments relative to the most recent
production value available at the forecast origin.
The increments were normalized by the training-data
range of daily oil production, which also served as
the residual scale $a_i$. For wind power, prediction
targets were normalized by the rated power of 2300 kW,
while $a_i$ was defined as the sample standard deviation
of the training power targets before normalization.

Baseline forecasters were trained separately for each
well or turbine and forecast horizon. Volve model
configurations and correction parameters were selected
using the five-fold expanding-window cross-validation
described in
Section~\ref{data-preprocessing-and-chronological-splits},
with three random seeds (101, 202, and 303) per fold.
Final baseline forecasters were trained using five
random seeds (1001--1005) for Volve and three
(101, 202, and 303) for wind power.
Each model--horizon--device--seed combination
constituted an evaluation unit, yielding 180 units
for Volve and 54 for wind power.
Forecast archives, residual histories, estimator
states, and adaptive risk statistics were maintained
separately for each evaluation unit.

\textbf{Baseline-forecaster training.}
For Volve, Transformer and LSTM configurations and
the number of XGBoost trees were selected by
cross-validation. For neural networks, the final
20\% of valid training targets were reserved for
early stopping, separated from the preceding
training targets by at least the forecast horizon.
Training was limited to 30--300 epochs, with a
patience of 50 epochs. Each network was subsequently
retrained on the full training set for the selected
number of epochs.

For wind power, neural-network configurations,
training epochs, and the number of XGBoost trees
were selected using the January validation period.
The selected forecasters were retrained on January
data to generate February forecasts.
The selected baseline-forecaster configurations
for both forecasting tasks are summarized in
Table~\ref{tab:forecaster-settings} in Appendix~A.

\textbf{Residual-KF and EWMA parameter selection.}
For each Volve model--horizon combination, a single
pair of KF noise variances $(Q,R)$ was selected
across 60 cross-validation units (four wells,
five folds, and three random seeds).
Selection minimized the unweighted mean of
corrected-to-persistence RMSE ratios, with
denominators bounded below by $10^{-12}$.
The persistence forecast used the most recent
target observation available at the forecast origin.
The selected parameters were shared across the
four wells. EWMA smoothing coefficients were
selected using the same criterion.

For wind power, correction methods and their
parameters were selected by minimizing the
unweighted mean of RMSE normalized by the
corresponding training-target sample standard
deviation. The selected settings were shared
across the three turbines. Additional KF and EWMA
configurations for method comparisons were selected
from their original candidate grids using the same
February validation criterion, without altering
the configurations used in the primary evaluation.

Table~\ref{tab:1} reports the KF noise variances
selected for Volve under the RMSE-based criterion.
The selected wind-power correction settings are
provided in Appendix~A.
For diagnostic comparison, alternative noise
parameters for the scalar local-level KF were
selected using innovation negative log-likelihood
(NLL).

\begin{table}[!htbp]
\centering
\begin{minipage}{\linewidth}
\centering
\caption{Selected residual-KF noise variances
for Volve forecasts.}
\label{tab:1}

{\PaperTableSetup
\setlength{\tabcolsep}{5pt}
\renewcommand{\arraystretch}{1.15}

\begin{tabular*}{0.85\linewidth}
{@{\extracolsep{\fill}}lccc@{}}
\toprule
\PaperTableHead{Baseline forecaster} &
\PaperTableHead{Forecast horizon\\(days)} &
\PaperTableHead{$Q$} &
\PaperTableHead{$R$} \\
\midrule

\multirow{3}{*}{Transformer}
& 1  & $10^{-1}$   & $10^{2}$ \\
& 7  & $10^{-1.5}$ & $10^{2.5}$ \\
& 14 & $10^{-1.5}$ & $10^{2.5}$ \\
\midrule[0.3pt]

\multirow{3}{*}{LSTM}
& 1  & $10^{-1}$ & $10^{2}$ \\
& 7  & $10^{0}$  & $10^{3}$ \\
& 14 & $10^{0}$  & $10^{4}$ \\
\midrule[0.3pt]

\multirow{3}{*}{XGBoost}
& 1  & $10^{4}$ & $10^{6}$ \\
& 7  & $10^{0}$ & $10^{2}$ \\
& 14 & $10^{4}$ & $10^{7}$ \\
\bottomrule
\end{tabular*}
}

\PaperTableNote{
Note: $Q$ denotes the process-noise variance
per calendar day, and $R$ denotes the
measurement-noise variance, both on the
normalized residual scale.
}
\end{minipage}
\end{table}

\textbf{Learning-based residual estimators.}
Frozen ridge regression, rolling ridge regression,
and a multilayer perceptron (MLP) were evaluated
as alternative residual estimators.
Following Section~\ref{subsec:kalman-recursion},
each training pair associated the $L$ most recently
available normalized residuals at a historical
forecast origin with the normalized residual of its
corresponding forecast target.
Input residuals were ordered from newest to oldest
and zero-padded when necessary.
A training pair became eligible for fitting only
after its target observation became available.

Training samples were constructed from out-of-sample
baseline forecasts generated during development.
Residual estimators were fitted separately for each
baseline-forecaster, device, and forecast-horizon
combination, pooling samples from the three
development seeds.
Hyperparameters were selected for each model--horizon
combination and shared across devices.
Feature and target standardization used only the
corresponding fitting samples.

For Volve, hyperparameters were selected on the
fourth cross-validation fold using fitting samples
from the first three folds whose target observations
were available before the first validation forecast
origin. Selection minimized the unweighted mean of
corrected-to-persistence RMSE ratios.
Final fitting used eligible out-of-sample samples
from all five development folds available before
testing.

For wind power, observations from 1--7 February
were used for fitting and forecasts from
8--14 February for validation, with fitting labels
restricted to those available before the first
validation forecast origin.
Selection minimized the unweighted mean of RMSE
normalized by the training-target standard
deviation. Final fitting used eligible observations
from 1--14 February available before testing.

Learning-based hyperparameters were selected using
fixed-strength correction.
Frozen ridge regression and MLP retained their
fitted parameters during testing, whereas rolling
ridge regression was refitted after every 20 newly
available eligible training pairs using up to 500
of the most recent eligible labeled samples.
Its pre-test standardization parameters remained
fixed throughout online evaluation.

Candidate hyperparameter settings and the final training configuration are provided in the supplementary material.

\textbf{Adaptive correction strength.}
Adaptive correction used the candidate strength set
$\mathcal W=\{0,0.25,0.5,0.75,1\}$.
A common feedback half-life $H_d$ was selected from
$\{30,60,120\}$ using corrected-to-baseline RMSE
ratios averaged hierarchically across validation
units, model--horizon combinations, and the two
application scenarios, with equal weighting at
each level.
The selected value of $H_d=60$ eligible risk-update
events was used for both application scenarios
throughout testing.

The risk statistics $G_{p,j}$ in
Eq.~\eqref{eq:strength-risk} were maintained
separately for each residual estimator and
forecasting stream.
During Volve cross-validation, risk initialization
used only eligible feedback from preceding folds.
For the original wind-power KF and EWMA validation
experiments, the risk statistics were initialized
to zero.
Learning-based residual estimators used
chronologically held-out development forecasts
for risk initialization.
The zero-strength statistic was initialized as
$G_{0,0}=0$, and all statistics were initialized
to zero when no eligible initialization feedback
was available.
The selection tolerance in
Eq.~\eqref{eq:strength-selection} was set to
$\epsilon_G=10^{-12}$.

\subsection{Online Evaluation Protocol}
\label{online-evaluation-protocol}

Baseline forecasters were retrained using the
configurations selected in
Section~\ref{model-training-and-parameter-selection}.
For Volve, training followed the final cutoff dates
specified in
Section~\ref{data-preprocessing-and-chronological-splits}.
For wind power, training-target cutoffs were
23:50 and 23:00 UTC on 29 February 2016 for the
10-min and 1-h horizons, respectively.
Baseline-forecaster parameters and correction
hyperparameters remained fixed throughout testing,
while residual estimators followed their prescribed
online update rules.

In the primary evaluation, valid target observations
were assumed to become available at their target
times, i.e., $\tau_y(v)=v$.
Additional feedback delays and missing feedback
were examined separately in
Section~\ref{comparative-and-robustness-experiments}.

The scalar KF was initialized with
$\widehat s_0^+=0$ and $P_0^+=1$, and the EWMA
residual estimate was initialized to zero.
For Volve, recursive residual estimators underwent
a 30-calendar-day warm-up using eligible feedback
before test evaluation.
For wind power, the recursive estimators were
initialized before the first test forecast at
each horizon.

The adaptive risk statistics $G_{0,j}$ were
initialized using development-period loss differences
available before the first test forecast.
Initialization used cross-validation results for
Volve and validation losses from 1--14 February
for the original wind-power KF and EWMA configurations.
Learning-based estimators used chronologically
held-out development forecasts, as described in
Section~\ref{model-training-and-parameter-selection}.

Online evaluation followed
Algorithm~\ref{alg:crsc-online}.
Newly available feedback was processed before forecast
issuance, with forecast references and constrained
baseline and candidate forecasts archived as specified
in Section~\ref{subsec:online-procedure}.
The KF recursion advanced daily for Volve and at
10-min intervals for wind power, with prediction-only
steps in the absence of valid feedback.
The elapsed-time increments $\Delta_q$ were measured
in calendar days and 10-min units, respectively.

For Volve, the forecast-reference mapping
$\mathcal A_{d,t}$ denormalized predicted production
increments and added the latest daily oil production
available at issuance.
Shut-in status was determined from the available
daily on-stream duration.
For wells recorded as shut in, the forecast reference
was set to zero and $\mathcal C_{d,t}=\{0\}$.
Otherwise, including cases with unknown operating
status, $\mathcal C_{d,t}=[0,+\infty)$.

For wind power, $\mathcal A_{d,t}$ denormalized
baseline predictions and clipped them to
$[0,2300]$ kW, with $\mathcal C_{d,t}=[0,2300]$ kW.
For both applications, the issue-time projection
$\mathcal P_{d,t}$ was applied to baseline,
candidate, and corrected forecasts according to
Eq.~\eqref{eq:constraint-projection}.

\subsection{Comparative and Robustness Experiments}
\label{comparative-and-robustness-experiments}

We conducted comparative and robustness experiments
to assess residual estimation, correction strength,
feedback availability, and operating-state constraints.
Unless otherwise specified, all comparisons used the
same frozen baseline forecasts, evaluation samples,
feedback schedules, and output constraints.
Identity correction retained the constrained baseline
output. Fixed-strength correction used $w_t=1$ for
non-identity methods, while adaptive correction
followed
Section~\ref{model-training-and-parameter-selection}.

\textbf{Residual-estimation method comparisons.}
Residual KF, EWMA, and identity correction were
compared under fixed correction strength across
all nine Volve model--horizon combinations.
For Volve Transformer forecasts at all three
horizons, residual KF was also compared with
direct application of the most recently
available normalized residual.

To distinguish residual correction from direct
forecast smoothing, residual KF was compared with
a KF applied directly to the baseline forecast
sequence for Volve Transformer forecasts at the
1-, 7-, and 14-day horizons.
The direct-output KF was tuned using the same
60 cross-validation units and selection criterion
as residual KF, with its parameters fixed during
testing.

\textbf{Learning-based correction comparisons.}
Residual KF and EWMA were further compared with
frozen ridge regression, rolling ridge regression,
and MLP-based residual correction under both fixed
and adaptive strengths.
The comparison covered all three baseline forecasters
at the 7-day horizon for Volve and the 1-h horizon
for wind power, comprising 60 well--seed and
27 turbine--seed evaluation units, respectively.
Learning-based correctors followed the fitting
and selection protocols described in
Section~\ref{model-training-and-parameter-selection}.
These extended comparisons reused previously
examined test periods, and the MLP stopping-rule
revision is documented in the supplementary material.

\textbf{Robustness to delayed and missing feedback.}
Feedback robustness was evaluated using 7-day
Volve Transformer forecasts and 1-h wind-power
LSTM forecasts, comprising 20 well--seed and
nine turbine--seed units, respectively.

Additional feedback delays were set to 0, 1, 3,
and 7 days for Volve and 0, 10, 30, and 60 minutes
for wind power.
Random feedback missingness was evaluated at nominal
rates of 0\%, 10\%, 30\%, and 50\%, with five
prespecified random masks at each nonzero level.
The masks were shared across residual estimators,
correction-strength settings, and baseline-model
seeds. Delay and missingness were examined separately.

Identity correction, EWMA, and residual KF were
compared under these conditions, with both fixed
and adaptive strengths for the non-identity methods.
Perturbations were applied only to feedback originally
scheduled to arrive at or after the first scored
forecast origin, leaving pre-test initialization
unchanged.
Both residual-state and adaptive-risk updates used
the perturbed feedback stream, while baseline
forecasts, evaluation targets, and selected correction
parameters remained unchanged.

\textbf{Future-label counterfactual experiments.}
Temporal non-anticipativity of the online correction
procedure was examined by perturbing future target
observations and comparing forecasts issued before
selected cutoffs.

Under fixed-strength correction, the experiment
covered 180 Volve evaluation units with three
cutoffs per unit. Three perturbations were considered:
adding or subtracting twice the training-target
standard deviation, and random permutation.
A positive control deliberately allowed access to
future observations to assess whether the test could
detect information leakage.

Under adaptive correction, the experiment covered
all 234 evaluation units across the two forecasting
tasks, with three cutoffs per unit.
Target observations at and after each cutoff were
increased by $0.25a_i$, with perturbed wind-power
targets clipped to the rated-power range.
Both pre-cutoff forecasts and their selected
correction strengths were compared between the
original and perturbed conditions.

\textbf{Operating-state gating comparison.}
The effect of shut-in gating was evaluated for
Volve Transformer forecasts at the 1- and 7-day
horizons across four wells and five random seeds.
Both settings used adaptive residual-KF correction
with identical original baseline forecasts, KF
parameters, candidate strengths, and non-negativity
constraints.
Forecast references and residual feedback were
constructed according to the corresponding gating
rules. RMSE was calculated over the full test
period for each well--seed unit and macro-averaged
across units.

\subsection{Evaluation Metrics and Computational Assessment}
\label{evaluation-metrics-and-computational-assessment}

\textbf{Forecast accuracy and metric aggregation.}
Forecast accuracy was evaluated using root mean
square error (RMSE) and mean absolute error (MAE), supplemented by weighted
absolute percentage error (WAPE), mean absolute
percentage error (MAPE), and the 95th percentile
of absolute error (P95AE).
Metric definitions and calculation conditions are
provided in Appendix~A.

RMSE was the primary metric for oil-production
forecasting, whereas MAE was emphasized for
wind-power forecasting.
Metrics were first calculated for each
model--horizon--device--seed evaluation unit
and then macro-averaged with equal weighting
across units within each model--horizon combination.
Pooled-sample metrics were calculated directly
from all corresponding forecasts and observations.
For seed-ensemble evaluation, forecasts were
averaged across random seeds at each target time
before metric calculation on the pooled device
samples.

Relative error reductions were calculated against
the corresponding identity-correction forecasts
under the same operating constraints.
For random feedback missingness, macro-averaged
errors and relative reductions were calculated
separately for each mask and then averaged across
the five masks. The minimum--maximum range
quantified variability across masks. 

\textbf{Performance variability and paired comparisons.}
For Volve, cross-seed variability was quantified
by the sample standard deviation of the four-well
mean RMSE across five random seeds.
Improvements were also counted at the seed and
well--seed levels according to reductions in
the four-well mean RMSE and unit-level RMSE,
respectively.

For wind power, paired error differences were
calculated as corrected minus baseline absolute
or squared errors at each evaluated target time.
The 95\% confidence intervals for macro-averaged
paired differences were estimated using a circular
moving-block bootstrap \cite{politis1992circular}.
Blocks contained six consecutive 10-min observations
(1 h), with 3,000 bootstrap replicates generated
within each turbine--seed sequence.
A sensitivity analysis used synchronous block
resampling across all sequences.

\textbf{Forecast-error and innovation diagnostics.}
Forecast errors were defined as
$\varepsilon=y-\widehat y$,
with positive and negative values indicating
underprediction and overprediction, respectively. Temporal dependence in forecast errors was examined
using the autocorrelation function (ACF) and the
Ljung--Box test at 10 lags \cite{ljung1978test}.
ACFs were calculated at calendar-time lags,
while the Ljung--Box test used valid observations
within each series.

Kalman-filter innovation consistency was assessed
using the normalized innovation squared (NIS),
$\mathrm{NIS}_q=\nu_q^2/S_q$, and the Gaussian
innovation negative log-likelihood (NLL),
$\ell_q=\tfrac{1}{2}
[\log(2\pi S_q)+\nu_q^2/S_q]$,
where $\nu_q$ and $S_q$ are defined in
Section~\ref{subsec:kalman-recursion}.
For correctly calibrated scalar Gaussian innovations,
NIS follows a chi-squared distribution with one
degree of freedom, with a theoretical mean of 1
and a 95th percentile of approximately 3.841.
These values served as references for assessing
innovation-variance consistency.

To distinguish changes in systematic forecast error
from changes in error dispersion, MSE was decomposed
as $\mathrm{MSE}=\bar{\varepsilon}^{\,2}+V_\varepsilon$,
where $\bar{\varepsilon}$ denotes the mean forecast
error and
$V_\varepsilon=n^{-1}\sum_{k=1}^{n}
(\varepsilon_k-\bar{\varepsilon})^2$.
The reductions in both components were calculated
as baseline minus corrected values for each
well--seed unit and then averaged across the
five seeds for each well.

\textbf{Computational assessment.}
Computational overhead was assessed using single-call
timing, sequence processing, and sequential replay
benchmarks.

For representative baseline forecasters at the
7-day Volve horizon, single-call benchmarks compared
baseline inference with inference incorporating
non-negativity projection and one scalar KF
recursion step. Each setting used five warm-up runs
and 100 timed repetitions with fixed-shape inputs.
For stored forecast sequences, non-negativity
projection alone was compared with residual-KF
processing and operating-state gating, using
10 warm-up runs and 100 timed repetitions.

Sequential replay benchmarks compared the residual
estimators using one evaluation unit per
dataset--forecaster combination, selected as the
first device in alphabetical order with the lowest
baseline-model seed.
After one warm-up replay, five full replays were
timed on an Intel Core i7-14650HX CPU using one
numerical-library thread.
The median runtime per forecast origin was reported.

Replay timings included residual updates,
candidate-forecast storage, adaptive-risk updates,
output projection, and learned-estimator inference,
as well as online refitting where applicable.
Baseline inference, file I/O, and offline fitting
were excluded. Models and data were loaded before
timing. Further computational details are provided
in the supplementary material.

\section{Results}
\label{results}

\subsection{Oil-Well Forecasting Performance}
\label{oil-well-forecasting-performance}

Residual-KF correction reduced macro-averaged RMSE
across all nine Volve model--horizon combinations
under both fixed and adaptive correction strengths
(Table~\ref{tab:2}).
The unweighted mean relative RMSE reductions
across these combinations were 12.85\% and
13.49\%, respectively.
Under adaptive strength, the reductions ranged
from 3.38\% to 33.19\%.

\begin{table}[!htbp]
\centering
\begin{minipage}{\linewidth}
\centering
\caption{Volve forecasting performance under fixed
and adaptive correction strengths.}
\label{tab:2}

{\PaperTableSetup
\setlength{\tabcolsep}{3pt}
\renewcommand{\arraystretch}{1.15}

\begin{tabular*}{\linewidth}
{@{\extracolsep{\fill}}lccccc@{}}
\toprule
\PaperTableHead{Baseline\\forecaster} &
\PaperTableHead{Horizon\\(days)} &
\PaperTableHead{Baseline} &
\PaperTableHead{Fixed} &
\PaperTableHead{Adaptive} &
\PaperTableHead{Adaptive\\gain (\%)} \\
\midrule

\multirow{3}{*}{Transformer}
& 1 &
35.197\,\(\pm\)\,1.202 &
32.126\,\(\pm\)\,0.212 &
\textbf{32.118}\,\(\pm\)\,0.190 & 8.75 \\
& 7 &
71.307\,\(\pm\)\,5.784 &
65.941\,\(\pm\)\,3.454 &
\textbf{65.138}\,\(\pm\)\,3.445 & 8.65 \\
& 14 &
80.342\,\(\pm\)\,6.631 &
75.874\,\(\pm\)\,6.814 &
\textbf{74.780}\,\(\pm\)\,6.428 & 6.92 \\
\midrule[0.3pt]

\multirow{3}{*}{LSTM}
& 1 &
36.570\,\(\pm\)\,1.977 &
\textbf{32.548}\,\(\pm\)\,0.683 &
32.856\,\(\pm\)\,0.700 & 10.16 \\
& 7 &
55.442\,\(\pm\)\,3.635 &
\textbf{50.098}\,\(\pm\)\,2.568 &
50.290\,\(\pm\)\,2.198 & 9.29 \\
& 14 &
76.656\,\(\pm\)\,4.754 &
\textbf{73.355}\,\(\pm\)\,3.037 &
74.066\,\(\pm\)\,3.016 & 3.38 \\
\midrule[0.3pt]

\multirow{3}{*}{XGBoost}
& 1 &
44.983\,\(\pm\)\,2.252 &
\textbf{34.325}\,\(\pm\)\,0.325 &
34.402\,\(\pm\)\,0.361 & 23.52 \\
& 7 &
72.373\,\(\pm\)\,2.883 &
61.659\,\(\pm\)\,0.447 &
\textbf{59.644}\,\(\pm\)\,0.487 & 17.59 \\
& 14 &
122.280\,\(\pm\)\,5.654 &
85.135\,\(\pm\)\,1.548 &
\textbf{81.689}\,\(\pm\)\,1.367 & 33.19 \\
\bottomrule
\end{tabular*}
}

\PaperTableNote{
Note: RMSE values (m$^3$/day) are reported
as mean $\pm$ sample standard deviation of
the four-well mean RMSE across five seeds.
Both correction settings use residual KF.
Adaptive gain denotes the relative RMSE reduction
against the baseline.
Bold values indicate the lowest mean RMSE in
each row, without implying statistical significance.
}
\end{minipage}
\end{table}

Adaptive strength yielded lower RMSE than fixed
strength in five of the nine combinations,
including all three Transformer horizons and
the 7- and 14-day XGBoost forecasts.
Fixed-strength correction accounted for most
of the aggregate accuracy gains, while adaptive
strength provided further improvements in
selected configurations.

\begin{figure}[htbp]
\centering
\includegraphics[width=\linewidth]
{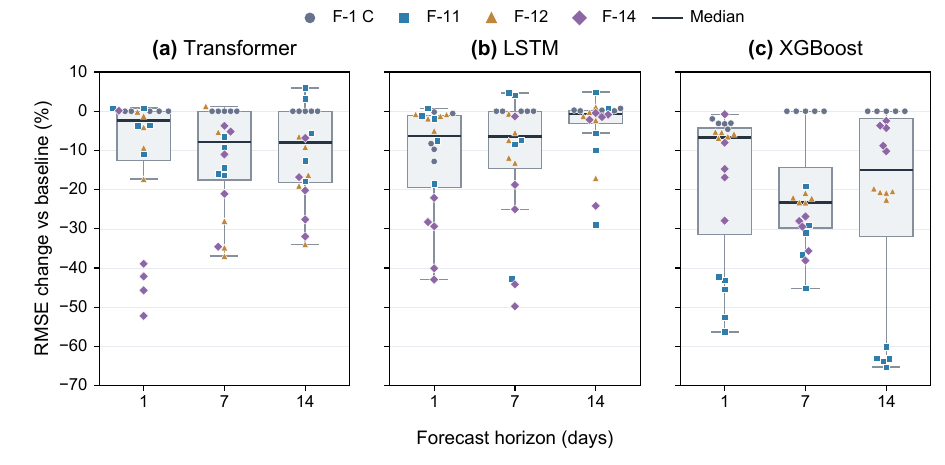}
\caption{Relative RMSE changes after adaptive
residual-KF correction for the Volve wells.
Each model--horizon combination contains
20 well--seed units.
Negative values indicate improvement.
Boxes show the median and interquartile range,
with whiskers following the 1.5-IQR rule.}
\label{fig:4}
\end{figure}

The aggregate improvements extended to most,
but not all, individual evaluation units.
Adaptive correction reduced the four-well mean
RMSE in 44 of the 45 model--horizon--seed
combinations and the unit-level RMSE in 133
of the 180 evaluation units
(Fig.~\ref{fig:4}).
The median relative RMSE change was negative
in every model--horizon combination.
The cross-seed standard deviation of the
four-well mean RMSE also decreased relative
to the baseline in all nine combinations
(Table~\ref{tab:2}).

The magnitude of improvement depended strongly
on the error characteristics of individual wells.
The largest relative reduction occurred for
14-day XGBoost forecasts, for which macro-averaged
RMSE decreased from 122.280 to 81.689 m$^3$/day.
Approximately 90\% of this decrease was
attributable to well F-11, where the mean
signed forecast error across five seeds
changed from $-227.046$ to $-38.071$ m$^3$/day,
indicating substantial compensation for
systematic overprediction.

\begin{figure}[htbp]
\centering
\includegraphics[width=\linewidth]
{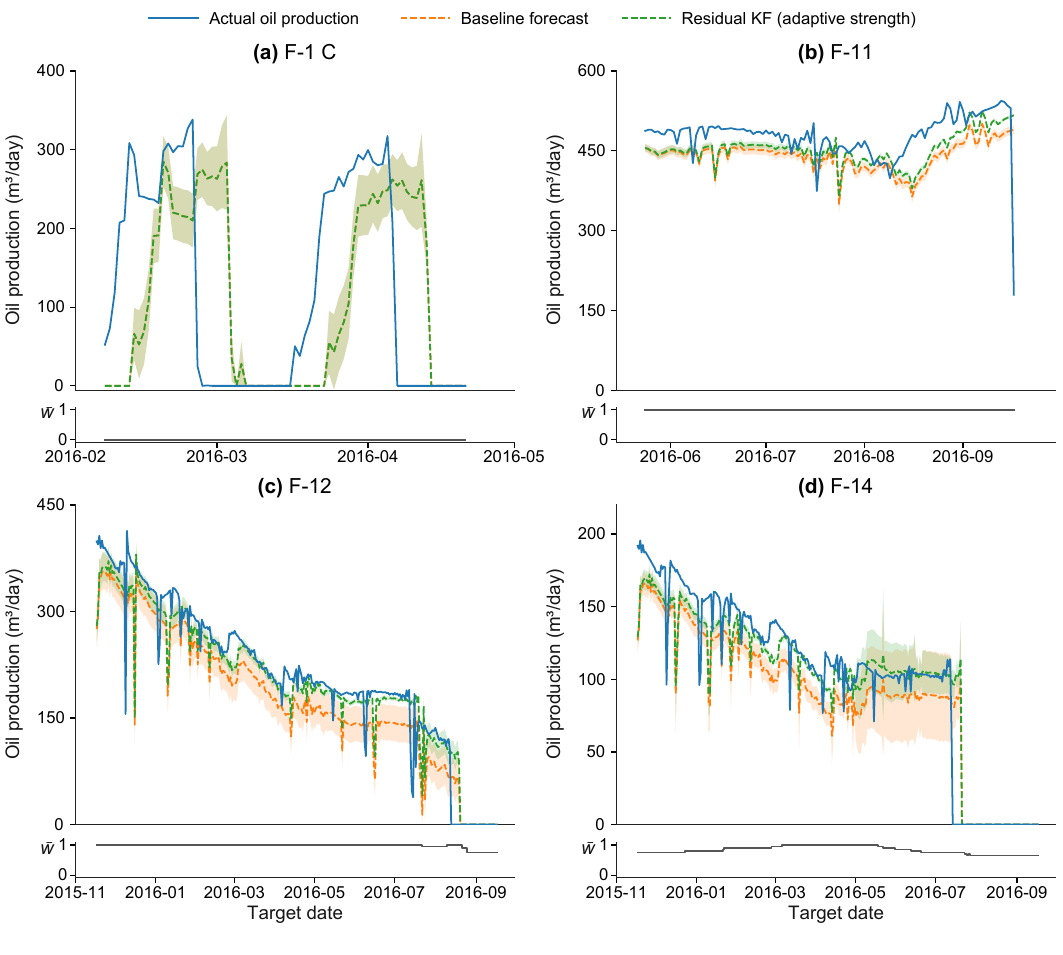}
\caption{Seven-day Transformer forecasts and
adaptive correction strengths for the four
Volve wells: (a) F-1 C, (b) F-11, (c) F-12,
and (d) F-14.
Forecast curves show the mean across five
random seeds, with shading indicating
$\pm 1$ sample standard deviation.
The lower panel of each group shows the
mean correction strength $\bar{w}$ across
the five seeds, aligned with the corresponding
forecast target dates.}
\label{fig:5}
\end{figure}

The seven-day Transformer forecasts reveal
distinct correction behaviors across wells
(Fig.~\ref{fig:5}).
At F-1 C, the mean correction strength remained
at zero, preserving the constrained baseline
forecasts.
In contrast, F-11 maintained full-strength
correction, while F-12 and F-14 exhibited
time-varying correction strengths.
For these three wells, residual correction
compensated for sustained underprediction
during substantial portions of the test period.
These observations illustrate how residual
estimation determines the proposed correction,
while adaptive strength regulates its application
according to historical forecasting performance.

\subsection{Wind-Power Forecasting Performance}
\label{wind-power-forecasting-performance}

The accuracy gains from residual correction extended
to wind-power forecasting, despite differences in
sampling frequency, forecast horizon, and operating
constraints.
With the validation-selected correction methods,
both fixed and adaptive strengths reduced
macro-averaged MAE in five of the six model--horizon
combinations (Table~\ref{tab:5}).
The unweighted mean relative MAE reductions across
all six combinations were 8.88\% and 8.31\%,
respectively.

\begin{table}[!htbp]
\centering
\begin{minipage}{\linewidth}
\centering
\caption{Wind-power forecasting performance under
fixed and adaptive correction strengths.}
\label{tab:5}

{\PaperTableSetup
\setlength{\tabcolsep}{3pt}
\renewcommand{\arraystretch}{1.15}

\begin{tabular*}{\linewidth}
{@{\extracolsep{\fill}}lcccccc@{}}
\toprule
\PaperTableHead{Baseline\\forecaster} &
\PaperTableHead{Forecast\\horizon} &
\PaperTableHead{Correction\\method} &
\PaperTableHead{Baseline} &
\PaperTableHead{Fixed} &
\PaperTableHead{Adaptive} &
\PaperTableHead{Adaptive\\gain (\%)} \\
\midrule

\multirow{2}{*}{Transformer}
& 10 min & EWMA
& 118.898 & \textbf{101.079} & 101.851 & 14.34 \\
& 1 h & EWMA
& 223.329 & \textbf{202.722} & 204.612 & 8.38 \\
\midrule[0.3pt]

\multirow{2}{*}{LSTM}
& 10 min & KF
& 117.729 & \textbf{99.825} & 100.904 & 14.29 \\
& 1 h & KF
& 218.191 & \textbf{200.196} & 200.625 & 8.05 \\
\midrule[0.3pt]

\multirow{2}{*}{XGBoost}
& 10 min & EWMA
& 106.255 & \textbf{100.280} & 101.184 & 4.77 \\
& 1 h & Identity
& 239.738 & 239.738 & 239.738 & 0.00 \\
\bottomrule
\end{tabular*}
}

\PaperTableNote{
Note: MAE values (kW) are averaged across nine
turbine--seed units. Estimators were selected
using development data and shared by both
strength settings.
Adaptive gain denotes the relative MAE reduction
against the baseline.
Bold values indicate the lowest MAE in rows
with non-identity correction, without implying
statistical significance.
}
\end{minipage}
\end{table}

\begin{figure}[htbp]
\centering
\includegraphics[width=\linewidth]
{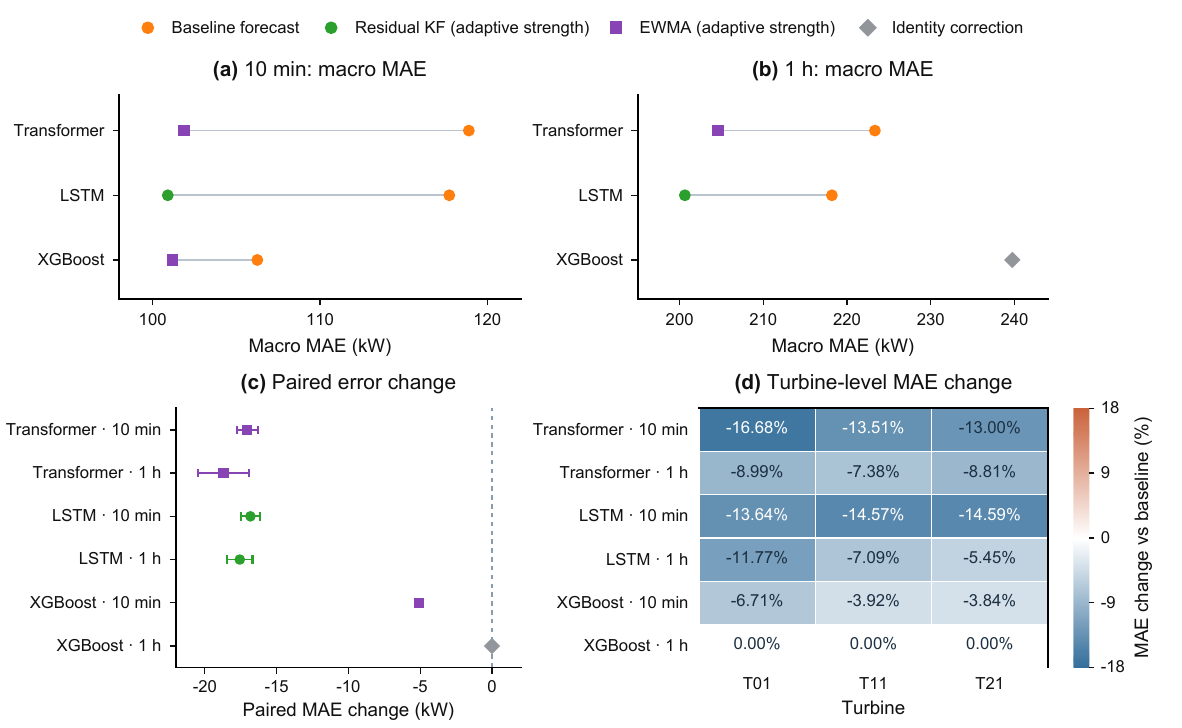}
\caption{Wind-power forecasting performance under
adaptive correction strength.
(a), (b) Macro-averaged MAE at the 10-min and
1-h horizons.
(c) Paired absolute-error differences
(corrected minus baseline) with 95\%
block-bootstrap confidence intervals.
(d) Turbine-level relative MAE changes
based on seed-averaged MAE.
Negative values in (c) and (d) indicate
improvement.}
\label{fig:9}
\end{figure}

Transformer and LSTM benefited from residual
correction at both forecast horizons.
Under adaptive strength, their relative MAE
reductions ranged from 8.05\% to 14.34\%
(Fig.~\ref{fig:9}(a),(b)).
For XGBoost, EWMA correction reduced MAE by
4.77\% at the 10-min horizon, whereas the
validation-selected identity correction retained
the baseline output at the 1-h horizon.
These results illustrate the flexibility of CRSC
in accommodating different residual estimators
across forecasting configurations.

The relative benefits of adaptive strength
depended on the evaluation metric.
Fixed strength yielded lower MAE in all five
non-identity combinations, whereas adaptive
strength yielded lower RMSE in four of them.
Across all six combinations, the mean relative
RMSE reductions under fixed and adaptive strengths
were 1.12\% and 1.80\%, respectively.
Adaptive strength also eliminated the RMSE
increases observed under fixed strength for
the 1-h Transformer and 10-min XGBoost forecasts.
This metric-dependent behavior is consistent
with the squared-loss criterion used for
adaptive strength selection.
Complete RMSE results are provided in
Supplementary Table S2.

Residual correction also compensated for systematic
forecast errors.
For the 1-h LSTM forecasts, the mean signed
forecast error across the nine evaluation units
changed from $-66.315$ to $-25.139$ kW,
indicating reduced systematic overprediction.
For the 1-h Transformer forecasts, the mean
selected correction strength was 0.470, and
the within-unit proportion of forecast origins
with zero strength averaged 30.84\%.
Adaptive correction therefore retained the
baseline output at a substantial proportion of
forecast origins rather than continuously
applying a nonzero correction.

The MAE improvements under adaptive strength
were consistent across individual turbines.
All five non-identity model--horizon combinations
reduced turbine-level MAE at each of the three
turbines, with relative reductions ranging from
3.84\% to 16.68\%
(Fig.~\ref{fig:9}(d)).
The 95\% confidence intervals for their
macro-averaged paired absolute-error differences
lay below zero (Fig.~\ref{fig:9}(c)), including
under synchronous time-block resampling.
For paired squared-error differences, the
confidence intervals lay below zero for the
four Transformer and LSTM combinations but
included zero for 10-min XGBoost.
The statistical evidence for MAE improvement
was therefore more uniform than that for
squared-error reduction.

\subsection{Effects of Residual Estimation and Correction Strength}
\label{comparison-of-correction-methods}

Residual KF achieved lower RMSE than direct-output
KF across all three evaluated Volve Transformer
horizons (Table~\ref{tab:3}).
At the 7-day horizon, residual KF achieved an RMSE
of 65.941 m$^3$/day, compared with 71.551 m$^3$/day
for direct-output KF and 75.946 m$^3$/day for direct
application of the latest available residual.
These results support the use of recursively estimated
forecast offsets rather than direct forecast smoothing
or reliance on the latest residual alone in the
evaluated configurations.

\begin{table}[!htbp]
\centering
\begin{minipage}{\linewidth}
\centering
\caption{Comparison of direct filtering and residual
correction for Volve Transformer forecasts.}
\label{tab:3}

{\PaperTableSetup
\setlength{\tabcolsep}{4pt}
\renewcommand{\arraystretch}{1.15}

\begin{tabular*}{\linewidth}
{@{\extracolsep{\fill}}ccccc@{}}
\toprule
\PaperTableHead{Horizon\\(days)} &
\PaperTableHead{Baseline} &
\PaperTableHead{Direct-output\\KF} &
\PaperTableHead{Latest\\residual} &
\PaperTableHead{Residual\\KF} \\
\midrule
1  & 35.197 & 35.197 & 39.391     & \textbf{32.126} \\
7  & 71.307 & 71.551 & 75.946 & \textbf{65.941} \\
14 & 80.342 & 80.146 & 100.154     & \textbf{75.874} \\
\bottomrule
\end{tabular*}
}

\PaperTableNote{
Note: RMSE values (m$^3$/day) are averaged across
20 well--seed units. Residual KF uses fixed strength
($w_t=1$). Bold values indicate the lowest
RMSE in each row, without implying statistical
significance.
}
\end{minipage}
\end{table}

Under fixed correction strength, residual KF achieved
lower RMSE than EWMA in seven of the nine Volve
model--horizon combinations.
At the 14-day horizon, the corresponding RMSE
advantages were approximately 5.05 m$^3$/day for
Transformer and 3.90 m$^3$/day for LSTM.

The relative performance of residual estimators
depended on the correction-strength policy
(Table~\ref{tab:correction-methods}).
For seven-day Volve forecasts, adaptive EWMA achieved
the lowest RMSE for all three baseline forecasters,
while adaptive KF outperformed the three learning-based
estimators.
For Transformer, EWMA and KF yielded RMSEs of 67.076
and 65.941 m$^3$/day under fixed strength, compared
with 63.259 and 65.138 m$^3$/day under adaptive
strength, reversing their relative ranking.
Frozen and rolling ridge regression also achieved
lower RMSE than KF in the fixed-strength Transformer
comparison.

\begin{table}[!htbp]
\centering
\begin{minipage}{\linewidth}
\centering
\caption{Forecasting performance of residual-correction
methods under fixed and adaptive strengths.}
\label{tab:correction-methods}

{\PaperTableSetup
\setlength{\tabcolsep}{3pt}
\renewcommand{\arraystretch}{1.15}

\begin{tabular*}{\linewidth}
{@{\extracolsep{\fill}}llrrrrrr@{}}
\toprule
\PaperTableHead{Baseline\\forecaster} &
\PaperTableHead{Strength} &
\PaperTableHead{Identity} &
\PaperTableHead{EWMA} &
\PaperTableHead{Residual\\KF} &
\PaperTableHead{Frozen\\Ridge} &
\PaperTableHead{Rolling\\Ridge} &
\PaperTableHead{MLP} \\
\midrule

\multicolumn{8}{@{}l}{
\textit{(a) Volve: 7-day forecasts,
macro-averaged RMSE (m$^3$/day)}
} \\
\midrule

\multirow{2}{*}{Transformer}
& Fixed
& 71.307 & 67.076 & 65.941
& 65.541 & \textbf{65.287} & 93.039 \\
& Adaptive
& 71.307 & \textbf{63.259} & 65.138
& 67.058 & 68.007 & 70.536 \\
\midrule[0.3pt]

\multirow{2}{*}{LSTM}
& Fixed
& 55.442 & 50.193 & \textbf{50.098}
& 52.137 & 56.506 & 82.717 \\
& Adaptive
& 55.442 & \textbf{50.111} & 50.290
& 53.740 & 53.235 & 53.664 \\
\midrule[0.3pt]

\multirow{2}{*}{XGBoost}
& Fixed
& 72.373 & 61.777 & \textbf{61.659}
& 68.355 & 82.241 & 96.646 \\
& Adaptive
& 72.373 & \textbf{59.619} & 59.644
& 66.800 & 71.585 & 68.562 \\

\midrule
\multicolumn{8}{@{}l}{
\textit{(b) Hill of Towie: 1-h forecasts,
macro-averaged MAE (kW)}
} \\
\midrule

\multirow{2}{*}{Transformer}
& Fixed
& 223.329 & \textbf{202.722} & 213.629
& 205.040 & 216.302 & 213.813 \\
& Adaptive
& 223.329 & \textbf{204.612} & 212.299
& 206.630 & 211.448 & 210.422 \\
\midrule[0.3pt]

\multirow{2}{*}{LSTM}
& Fixed
& 218.191 & 204.456 & 200.196
& \textbf{198.804} & 201.342 & 208.257 \\
& Adaptive
& 218.191 & 203.840 & 200.625
& \textbf{199.448} & 201.715 & 204.421 \\
\midrule[0.3pt]

\multirow{2}{*}{XGBoost}
& Fixed
& 239.738 & \textbf{202.060} & 208.977
& 215.378 & 207.983 & 216.283 \\
& Adaptive
& 239.738 & \textbf{204.940} & 208.525
& 218.651 & 208.417 & 218.618 \\
\bottomrule
\end{tabular*}
}

\PaperTableNote{
Note: Results are averaged across 20 well--seed
units in (a) and nine turbine--seed units in (b).
Identity correction yields the same output under
both strength settings. Bold values indicate the lowest error in each row,
without implying statistical significance.
}
\end{minipage}
\end{table}

Estimator rankings also depended on the evaluation
metric.
For 1-h wind-power forecasts under adaptive strength,
EWMA achieved the lowest MAE for Transformer and
XGBoost, whereas frozen ridge regression achieved
the lowest MAE for LSTM, at 199.448 kW compared
with 200.625 kW for KF.
In contrast, the corresponding RMSE comparison
favored KF for LSTM and XGBoost
(Supplementary Table S3).
Thus, the estimator yielding the lowest error
under one metric was not necessarily preferred
under another.

Adaptive strength reduced the adverse effects of
some fixed-strength corrections.
For example, the Volve Transformer MLP yielded
an RMSE of 93.039 m$^3$/day under fixed strength,
compared with the baseline RMSE of 71.307 m$^3$/day.
Adaptive strength reduced its RMSE to
70.536 m$^3$/day.

Overall, estimator rankings depended on both
the correction-strength policy and the evaluation
metric.
Residual KF and EWMA remained competitive with
the learning-based estimators across the evaluated
configurations.
The MLP comparisons reflect the training conditions
and convergence status documented in the
supplementary material.

\subsection{Forecast-Error and Innovation Diagnostics}
\label{forecast-error-and-innovation-diagnostics}

\begin{figure}[htbp]
\centering
\includegraphics[width=\linewidth]
{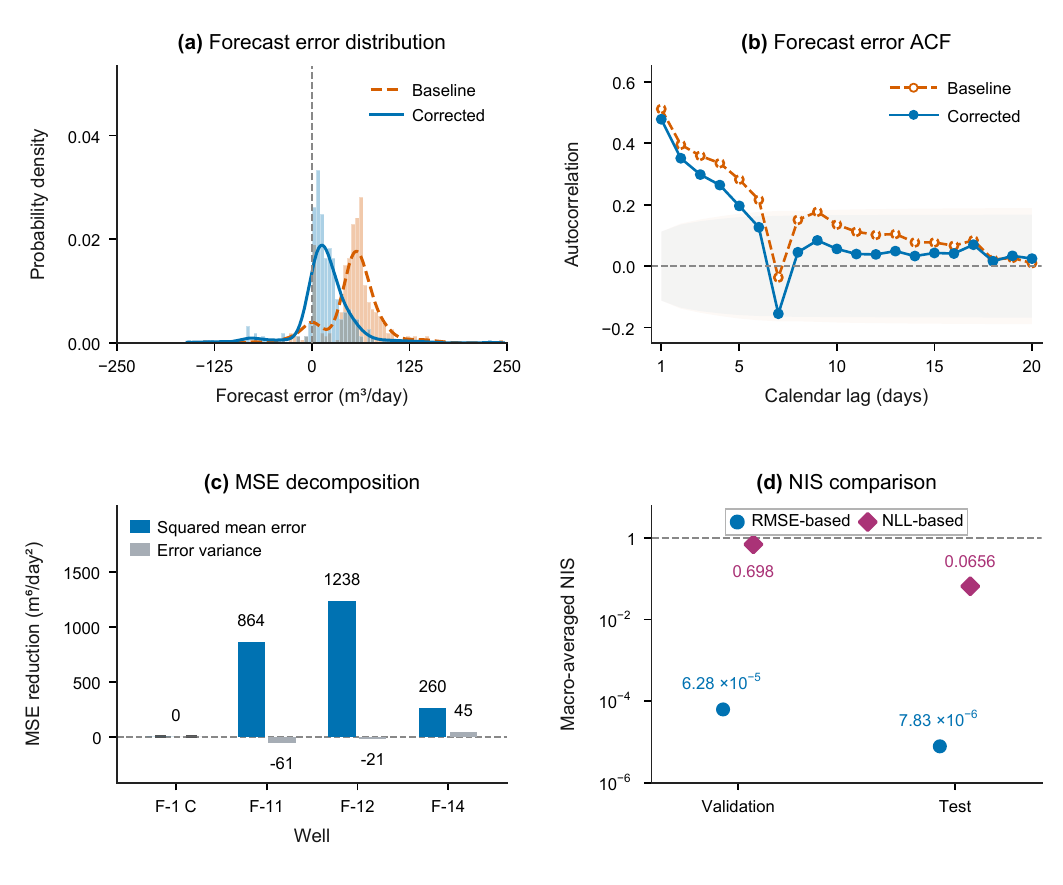}
\caption{Forecast-error and innovation diagnostics
for 7-day Volve Transformer forecasts.
(a) Forecast-error distributions and
(b) autocorrelation functions before and after
correction for well F-12 (seed 1001; 306 samples).
(c) Decomposition of MSE reductions into
squared-mean-error and error-variance components,
averaged across five seeds for each well.
Positive values indicate reductions in the
corresponding error components.
(d) Macro-averaged NIS under RMSE- and NLL-based
KF parameter selection on the validation and
test sets, with the theoretical mean of one
as reference.
Corrected forecasts in (a)--(c) use adaptive
correction strength.}
\label{fig:7}
\end{figure}

The error characteristics of residual-KF correction
were examined using the 7-day Volve Transformer
forecasts as a representative implementation of
CRSC.
For the representative F-12 forecast series
(seed 1001), adaptive correction reduced the
mean signed forecast error from 51.748 to
16.845 m$^3$/day, while the standard deviation
changed only slightly from 36.809 to
36.374 m$^3$/day (Fig.~\ref{fig:7}(a)).
The error distribution shifted toward zero
without a substantial reduction in dispersion,
indicating that the accuracy improvement in
this series primarily reflected compensation
for systematic underprediction.

The decomposition of MSE reductions across the
20 well--seed evaluation units further supports
this interpretation (Fig.~\ref{fig:7}(c)).
For F-11 and F-12, the squared mean error
decreased by approximately 864 and 1238
m$^6$/day$^2$, respectively, despite increases
in error variance of 61 and 21 m$^6$/day$^2$.
For F-14, both the squared mean error and error
variance decreased, by approximately 260 and
45 m$^6$/day$^2$, respectively.
Negligible changes were observed for F-1 C,
consistent with its zero-strength correction.
Thus, reductions in squared mean error accounted
for most of the MSE improvements in the three
wells receiving nonzero corrections.

For the representative F-12 series, residual
correction weakened short-lag error dependence.
Positive autocorrelation decreased at lags of
1--6 days, with the lag-one coefficient changing
from 0.511 to 0.478 (Fig.~\ref{fig:7}(b)).
The Ljung--Box test at 10 lags returned
$p<0.05$ for 15 of the 20 well--seed evaluation
units both before and after correction.
These results indicate that improvements in
forecasting accuracy can coexist with substantial
residual temporal dependence.

The KF parameter-selection criterion affected
the behavior of recursive residual estimation.
For the 7-day Transformer forecasts, RMSE-based
selection yielded a measurement-noise variance
of $R=10^{2.5}$, with Kalman gains ranging
from approximately 0.0064 to 0.0099 during testing.
These small gains limited the influence of
individual residual observations, resulting in
gradual adjustments of the estimated residual
state.
In contrast, innovation negative log-likelihood
(NLL) selection yielded $R=10^{-12}$ and gains
close to one, making the posterior state estimate
largely determined by the latest available
residual.

Point-forecast accuracy and innovation consistency
favored different KF parameter configurations.
The validation-period macro-averaged normalized
innovation squared (NIS) values were
$6.28\times10^{-5}$ and 0.698 for RMSE- and
NLL-based selection, respectively, decreasing
to $7.83\times10^{-6}$ and 0.0656 during testing
(Fig.~\ref{fig:7}(d)).
Although NLL-based selection produced NIS values
closer to the theoretical mean of one, both
configurations exhibited substantial deviations
from this reference during testing.
Under fixed-strength correction, their corresponding
macro-averaged RMSEs were 65.941 and 75.946
m$^3$/day, respectively.
These results illustrate that improved point-forecast
accuracy does not necessarily imply well-calibrated
innovation variances.

\subsection{Feedback Robustness and Operating-State Constraints}
\label{feedback-robustness-and-operating-state-constraints}

Under fixed-strength correction, forecasts issued
before the selected cutoffs remained unchanged in
all 1,620 future-label perturbation tests across
180 Volve evaluation units.
The positive control, which deliberately introduced
future-information access, altered pre-cutoff
forecasts in all nine model--horizon combinations.
Under adaptive strength, both pre-cutoff forecasts
and their selected correction strengths remained
unchanged in all 702 tests across 234 evaluation
units from the two forecasting tasks.
These results support the temporal non-anticipativity
of the implemented correction procedure.

\begin{figure}[!htbp]
\centering
\includegraphics[width=\linewidth]
{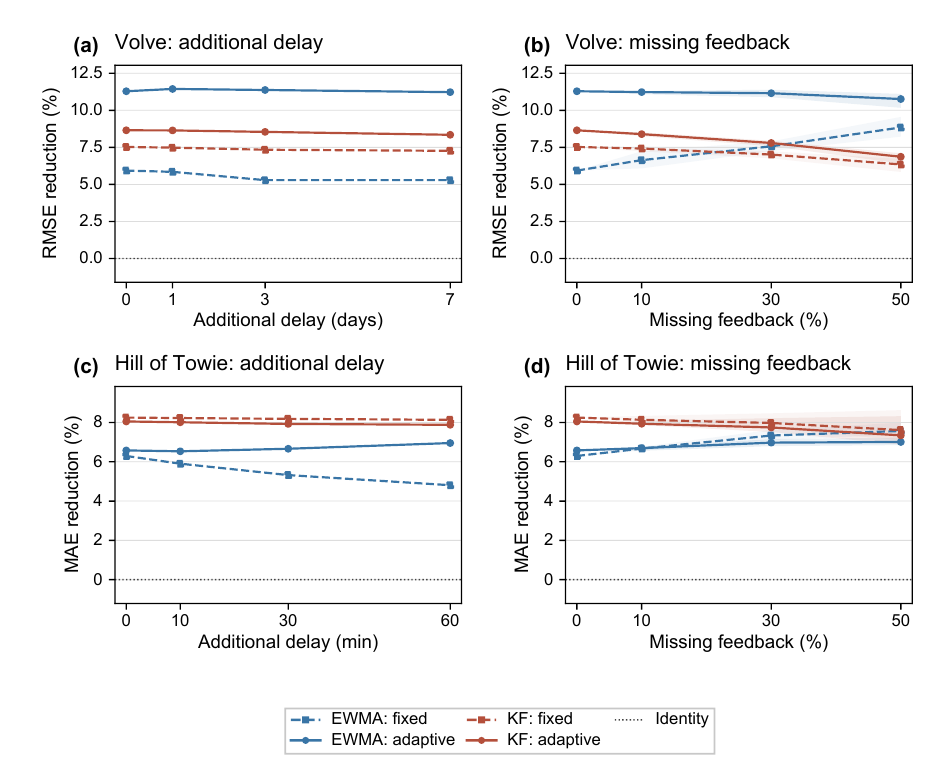}
\caption{Effects of additional feedback delay
and random feedback missingness on correction
gains.
(a, b) Relative RMSE reductions for seven-day
Volve Transformer forecasts (20 well--seed units).
(c, d) Relative MAE reductions for one-hour
wind-power LSTM forecasts (nine turbine--seed units).
Positive values indicate error reductions
relative to identity correction.
Dashed and solid lines denote fixed and
adaptive strengths, respectively.
For nonzero missingness levels, curves show
the mean relative reduction across five
random masks, with shading indicating the
minimum--maximum range across masks.}
\label{fig:feedback-robustness}
\end{figure}

Under adaptive strength, both residual KF and EWMA
retained positive gains in the primary evaluation
metrics across the examined feedback conditions
(Fig.~\ref{fig:feedback-robustness}).
For the 7-day Volve Transformer forecasts,
adaptive residual KF achieved relative RMSE
reductions of 8.65\% under the original feedback
schedule, 8.35\% with an additional 7-day delay,
and 6.87\% under 50\% random feedback missingness.
The corresponding reductions for adaptive EWMA
were 11.29\%, 11.23\%, and 10.76\%.
For the 1-h wind-power LSTM forecasts, adaptive
residual KF achieved MAE reductions of 8.05\%,
7.88\%, and 7.34\% under the original feedback
schedule, an additional 60-min delay, and 50\%
missingness, respectively.
The corresponding reductions for adaptive EWMA
were 6.58\%, 6.95\%, and 7.01\%.

The effects of restricted feedback depended on
both the residual estimator and correction strength.
While residual-KF gains generally decreased with
additional delay and missingness, EWMA exhibited
non-monotonic behavior.
For example, fixed-strength EWMA achieved a larger
RMSE reduction for Volve under 50\% missingness
(8.84\%) than under the original feedback schedule
(5.93\%).
Thus, reduced feedback availability did not
necessarily lead to poorer correction performance.
The relative robustness of the correction methods
also varied across the two forecasting tasks.
Complete results for all feedback conditions and
both evaluation metrics are provided in
Supplementary Table S4.

Shut-in gating substantially improved forecasting
accuracy in the evaluated Volve Transformer
configurations.
Under adaptive residual-KF correction, gating reduced
full-period macro-averaged RMSE from 44.629 to
32.118 m$^3$/day at the 1-day horizon and from
104.588 to 65.138 m$^3$/day at the 7-day horizon.
For targets whose forecast origins had known
shut-in status, the corresponding RMSE reductions
were more pronounced, from 66.710 to 2.964
m$^3$/day and from 199.882 to 33.662 m$^3$/day,
respectively.

\begin{figure}[!htbp]
\centering
\includegraphics[width=\linewidth]
{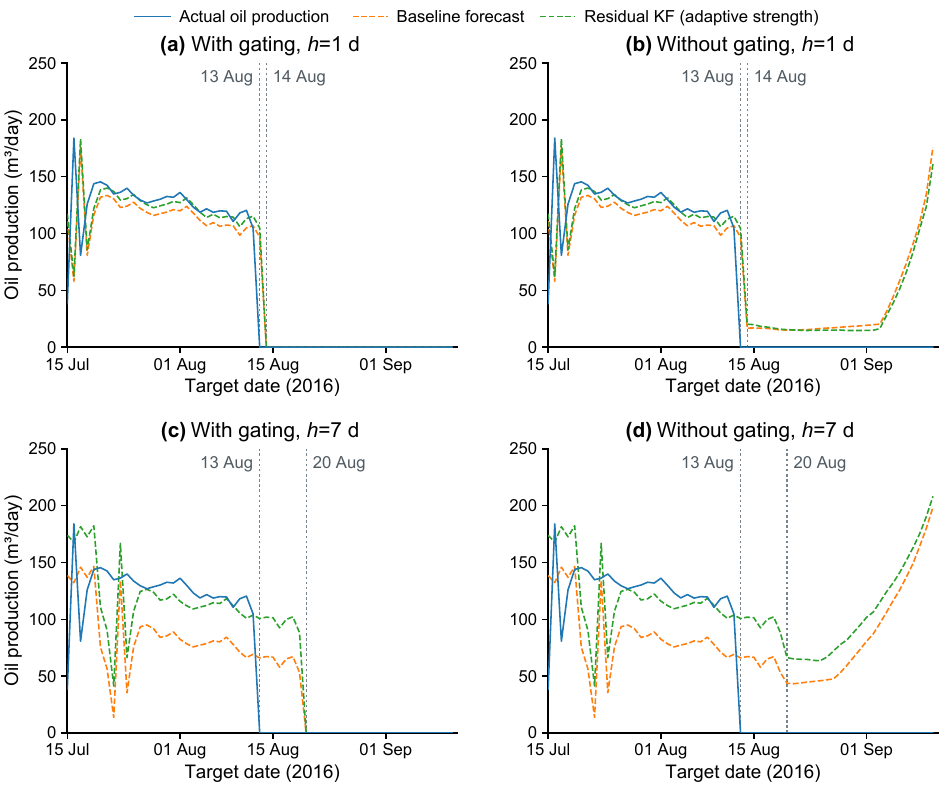}
\caption{Effect of shut-in gating on Transformer
forecasts for Volve well F-12.
The top and bottom rows correspond to 1-
and 7-day horizons, respectively, with
gating (left) and without gating (right).
Both settings use adaptive residual-KF
correction.
Forecast curves represent the means across
five random seeds.
Vertical lines indicate the shutdown date
(13 August 2016) and the first target dates
constrained by this shutdown
(14 and 20 August, respectively).}
\label{fig:8}
\end{figure}

The shutdown of well F-12 illustrates the
temporal boundary of operating-state constraints
(Fig.~\ref{fig:8}).
Production ceased on 13 August 2016.
Without gating, both baseline and corrected
forecasts remained positive after shutdown.
With gating, forecasts issued when shut-in
status was known were constrained to zero.
The first constrained target dates associated
with this shutdown were 14 August and 20 August
for the 1- and 7-day horizons, respectively.
At the 7-day horizon, forecasts targeting
13--19 August had been issued before the shutdown
information became available and were therefore
not constrained by that event.
This behavior illustrates the complementary roles
of operating-state constraints and residual
correction within the causal forecasting framework:
the former restrict forecast outputs according to
the operating information available at issuance,
whereas the latter adjusts subsequent forecasts
as residual feedback arrives.

\subsection{Computational Efficiency}
\label{computational-overhead}

Residual-KF correction introduced little additional
cost relative to baseline-model inference.
For a representative 7-day Volve Transformer
forecaster, the mean per-call runtime increased
from 17.207 to 17.231 ms after incorporating
non-negativity projection and one scalar KF
recursion step.
Similar behavior was observed for LSTM and XGBoost.
For stored forecast sequences containing
148--174 records, residual-KF processing and
operating-state gating increased the total
sequence-processing time by 0.278--0.282 ms
relative to non-negativity projection alone.

Sequential replay revealed differences in
computational cost among the residual estimators.
Across the three baseline forecasters, residual KF
required 0.139--0.150 ms per forecast origin for
Volve and 0.147--0.157 ms for wind power,
comparable to identity correction and EWMA.
Frozen ridge regression required 0.182--0.206 ms
and 0.199--0.216 ms, while MLP required
0.201--0.234 ms and 0.226--0.230 ms, respectively.
Rolling ridge regression incurred the largest
processing costs, at 0.384--0.493 ms for Volve
and 0.429--0.451 ms for wind power, including
periodic online refitting.
These timings are not directly comparable with
the preceding inference benchmarks because the
two benchmarks cover different operations.
Detailed results are provided in Supplementary
Table S5.

The low computational costs of KF and EWMA
are consistent with their recursive structures,
which require $O(1)$ operations per residual
feedback event.
For $J$ candidate strengths, candidate generation
and strength selection require $O(J)$ operations
per forecast origin, while risk updating requires
$O(J)$ operations per eligible feedback event
($J=5$ in this study).
These operations do not require reprocessing the
complete feedback history.
The computational cost of the full online procedure
also depends on forecast-archive management and
estimator-specific operations, including periodic
refitting for rolling ridge regression.

\section{Discussion}
\label{discussion}

CRSC separates the modeling of predictive relationships
from the estimation of forecast offsets.
The baseline forecaster captures relationships learned
from historical data, while the residual estimator
incorporates newly available information to compensate
for persistent forecast errors.
For Volve Transformer forecasts, residual KF achieved
lower RMSE than direct-output KF at all three horizons.
The error distributions and MSE decomposition further
indicated that the improvements for wells receiving
nonzero corrections arose mainly from reductions in
systematic forecast errors rather than uniform
reductions in error dispersion.
These findings illustrate the complementary roles
of baseline forecasting and residual estimation in
industrial time-series forecasting.

The effectiveness of residual correction depends
jointly on the residual estimator and the
correction-strength policy.
For seven-day Volve forecasts, residual KF achieved
lower RMSE than EWMA under fixed strength, whereas
EWMA achieved the lowest RMSE under adaptive strength
for all three baseline forecasters.
For one-hour wind-power LSTM forecasts, frozen ridge
regression achieved the lowest MAE under adaptive
strength.
These differences illustrate how estimator rankings
can change with the correction policy and evaluation
metric.
KF incorporates observations through state updates
with uncertainty-dependent gains, EWMA applies a
fixed smoothing coefficient, and regression-based
estimators learn mappings from recent residual
histories.
Their effectiveness depends on the temporal
characteristics of forecast errors and the available
development data.
The competitive performance of KF and EWMA highlights
the value of lightweight recursive estimators for
industrial forecast correction.

The direction and magnitude of the applied correction
jointly determine its effect on forecasting accuracy.
For an individual target, let
$\varepsilon^B=y-\widehat y^B$ denote the constrained
baseline forecast error and
$\Delta\widehat y=\widehat y^C-\widehat y^B$
the actual change in the forecast output.
The reduction in squared error satisfies
\begin{equation}
(\varepsilon^B)^2
-(\varepsilon^B-\Delta\widehat y)^2
=
\Delta\widehat y
\left(2\varepsilon^B-\Delta\widehat y\right).
\label{eq:correction-error-reduction}
\end{equation}
A strict improvement requires $\Delta\widehat y$
to have the same sign as $\varepsilon^B$ and satisfy
$0<|\Delta\widehat y|<2|\varepsilon^B|$.
Because the target is unknown at forecast issuance,
CRSC uses realized losses from archived candidate
forecasts to guide subsequent correction-strength
selection.
Output projection can alter the actual correction
applied to a forecast, motivating the evaluation
of candidate strengths using constrained outputs.
The Kalman gain regulates the incorporation of
residual observations into the estimated state,
whereas correction strength regulates the application
of the estimated offset before projection.
The inclusion of zero strength allows the constrained
baseline to be retained when historical losses
disfavor nonzero corrections.
The adaptive policy therefore provides a mechanism
for regulating correction magnitude in response to
historical forecasting performance.
Its benefits depend on the forecasting configuration
and evaluation metric, as illustrated by the
fixed- and adaptive-strength comparisons.

Observation availability and operating-state
information affect forecast correction through
different mechanisms.
Known operating states determine admissible forecast
outputs, while newly available residual feedback
informs subsequent offset estimation and strength
selection.
The F-12 shut-in experiment illustrates the
horizon-dependent effect of operating information
available at forecast issuance, and the future-label
counterfactual tests support the temporal
non-anticipativity of the implemented procedure.
In the representative feedback-perturbation
experiments, both KF and EWMA retained positive
gains in the primary evaluation metrics under
adaptive strength.
The effects of additional delays and random
missingness varied across estimators and correction
settings, suggesting that feedback usefulness
depends on its temporal characteristics and the
estimator's update mechanism, in addition to its
availability.

The two industrial applications illustrate the
modularity of CRSC.
Despite differences in sampling frequency, target
behavior, and operating conditions, both applications
use the same forecast-reference matching and
residual-estimation interface.
The selection of KF, EWMA, or identity correction
in the primary wind-power experiments illustrates
the flexibility of the framework across forecasting
configurations.
Recursive residual estimation and finite-candidate
strength selection enable lightweight online
implementation without reprocessing the complete
feedback history.
The computational results support this property
for KF and EWMA, while learning-based estimators
introduce additional inference or refitting costs.
The full online procedure also requires forecast
records to be retained for subsequent feedback
processing.

The evaluation was conducted on four Volve wells
and three Hill of Towie turbines over selected
periods.
Broader validation is needed to assess performance
across industrial systems and operating regimes.
Correction effectiveness depends on the persistence
and predictability of forecast errors, particularly
when residual behavior changes between development
and deployment.
The differences between development-selected methods
and test-period rankings motivate further investigation
of adaptive estimator selection.
The extended learning-based comparisons were
exploratory and covered a limited range of model
architectures and training configurations.
Combined feedback delays and missingness, prolonged
feedback interruptions, and operating-state-dependent
missingness also warrant further investigation.
The innovation diagnostics motivate the development
of residual models with improved variance calibration.
Future work will explore adaptive residual estimation,
estimator selection, and uncertainty-aware correction
under broader operating and feedback conditions.

\section{Conclusions}
\label{conclusions}

This study presented a causal residual-state
correction (CRSC) framework for industrial
time-series forecasting.
CRSC separates residual estimation from
correction-strength selection through a
model-agnostic post-processing procedure.
Newly available observations are matched with
archived forecast references to estimate residual
offsets without retraining the baseline forecaster.
The adaptive mechanism evaluates archived candidate
forecasts under their original issue-time constraints,
incorporating operating-state information into
subsequent correction decisions.
A common residual-estimation interface supports
different estimators across forecasting configurations.

Experiments on four Volve wells and three
Hill of Towie wind turbines demonstrated the
effectiveness of CRSC across different baseline
forecasters and forecast horizons.
Adaptive residual-KF correction achieved an
unweighted mean relative reduction of 13.49\%
in macro-averaged RMSE across nine oil-production
model--horizon combinations.
For wind-power forecasting, development-selected
correction methods under adaptive strength achieved
a mean relative reduction of 8.31\% in macro-averaged
MAE across six combinations, with improvements in
five and unchanged performance in one.
Comparative experiments revealed that estimator
rankings depended on the correction-strength
policy and evaluation metric.
Error diagnostics indicated that the improvements
in the examined oil-well forecasts arose primarily
from compensation for systematic forecast errors.
KF and EWMA provided computationally inexpensive
implementations and remained competitive with
learning-based estimators.

The future-label counterfactual tests supported the non-anticipativity of the correction procedure.
Under adaptive strength, both KF and EWMA retained
positive gains in the primary evaluation metrics
across the examined feedback delays and random
missingness levels in selected configurations.
The shut-in gating experiments further illustrated
the role of issue-time operating information in
forecast correction.
These findings highlight the value of coordinating
residual estimation, feedback-based correction
decisions, and operating-state constraints within
a unified online forecasting framework.
Further research will explore adaptive residual
estimation and uncertainty-aware correction under
broader operating and feedback conditions.

\appendix

\section{Model settings and supplementary results} \label{appA}
\setcounter{table}{0}

\subsection{Baseline-forecaster and correction settings}
\label{app:forecaster-settings}

Table~\ref{tab:forecaster-settings} summarizes the
selected baseline-forecaster configurations for
both forecasting tasks. Configurations shared
across forecast horizons are reported jointly.

\begin{table}[!htbp]
\centering
\begin{minipage}{\linewidth}
\centering
\caption{Baseline-forecaster configurations for
Volve and wind-power forecasting.}
\label{tab:forecaster-settings}

{\PaperTableSetup
\setlength{\tabcolsep}{3pt}
\renewcommand{\arraystretch}{1.15}

\begin{tabular*}{\linewidth}
{@{}l@{\hspace{2em}}c@{\extracolsep{\fill}\hspace{2\tabcolsep}}cccccc@{}}
\toprule
\multicolumn{8}{@{}l}{
\textit{(a) Transformer}} \\
\midrule
\PaperTableHead{Dataset} & \PaperTableHead{Horizon} &
\PaperTableHead{$d_{\mathrm{model}}$} & \PaperTableHead{FFN} &
\PaperTableHead{Layers} & \PaperTableHead{Dropout} &
\PaperTableHead{LR} & \PaperTableHead{Epochs} \\
\midrule
\multirow{2}{*}{Volve} & 1, 14 d & 64 & 128 & 2
& 0.22 & $9\times10^{-5}$ & * \\
& 7 d & 64 & 128 & 2
& 0.30 & $7\times10^{-5}$ & * \\
\midrule[0.3pt]
\multirow{2}{*}{Wind} & 10 min & 32 & 64 & 1
& 0.25 & $3\times10^{-4}$ & 50 \\
& 1 h & 16 & 32 & 1
& 0.10 & $10^{-3}$ & 25 \\
\midrule
\end{tabular*}\par\nointerlineskip

\begin{tabular*}{\linewidth}
{@{}l@{\hspace{2em}}c@{\extracolsep{\fill}\hspace{2\tabcolsep}}ccccc@{}}
\multicolumn{7}{@{}l}{
\textit{(b) LSTM}} \\
\midrule
\PaperTableHead{Dataset} & \PaperTableHead{Horizon} &
\PaperTableHead{Hidden dim.} & \PaperTableHead{FC units} &
\PaperTableHead{Dropout} & \PaperTableHead{LR} &
\PaperTableHead{Epochs} \\
\midrule
\multirow{2}{*}{Volve} & 1, 7 d & 64 & 64
& 0.10 & $10^{-4}$ & * \\
& 14 d & 128 & 64
& 0.30 & $7\times10^{-5}$ & * \\
\midrule[0.3pt]
\multirow{2}{*}{Wind} & 10 min & 16 & 16
& 0.10 & $10^{-3}$ & 100 \\
& 1 h & 16 & 16
& 0.10 & $10^{-3}$ & 50 \\
\midrule
\end{tabular*}\par\nointerlineskip

\begin{tabular*}{\linewidth}
{@{}l@{\hspace{2em}}c@{\extracolsep{\fill}\hspace{2\tabcolsep}}cccccc@{}}
\multicolumn{8}{@{}l}{
\textit{(c) XGBoost}} \\
\midrule
\PaperTableHead{Dataset} & \PaperTableHead{Horizon} &
\PaperTableHead{Trees} & \PaperTableHead{Depth} &
\PaperTableHead{LR} & \PaperTableHead{Child wt.} &
\PaperTableHead{$L_1$} & \PaperTableHead{$L_2$} \\
\midrule
Volve & All & 800 & 3
& 0.02 & 1 & 0 & 5 \\
\midrule[0.3pt]
\multirow{2}{*}{Wind} & 10 min & 100 & 2
& 0.05 & 2 & 0 & 1 \\
& 1 h & 50 & 2
& 0.05 & 2 & 0 & 1 \\
\bottomrule
\end{tabular*}
}

\PaperTableNote{
Note: FFN denotes the feedforward hidden dimension;
FC, fully connected; LR, learning rate;
and Child wt., minimum child weight.
All Transformers use two attention heads,
and all LSTMs use one recurrent layer.
Neural-network batch sizes are 63 for Volve
and 64 for wind power.
XGBoost row and feature subsampling fractions
are both 0.85.
All denotes the 1-, 7-, and 14-day horizons.
* indicates epochs selected by the early-stopping
procedure.
}
\end{minipage}
\end{table}

For the primary wind-power evaluation, the selected
residual-KF parameters $(Q,R)$ for LSTM were
$(1,100)$ at the 10-min horizon and $(10^{-4},100)$
at the 1-h horizon.
Both parameters are defined on the normalized
residual scale, with $Q$ representing the
process-noise variance per 10-min interval.
EWMA with $\alpha=0.05$ was selected for both
Transformer horizons and the 10-min XGBoost
horizon, while identity correction was selected
for 1-h XGBoost.
Configurations were shared across turbines and
seeds, with residual states maintained separately
for each forecasting stream.

\subsection{Evaluation metrics and fixed-strength results for Volve}

For each evaluation unit, let \(n\) denote the number of valid scored
samples, and let \(y_k\) and \(\widehat{y}_k\) denote the observed target
and forecast for sample \(k\), respectively. Define the forecast error
as \(\varepsilon_k=y_k-\widehat{y}_k\) and let
\(\mathcal{I}_{+}=\{k\in\{1,\ldots,n\}:y_k>10^{-6}\}\).
The five metrics are
\begin{align*}
\mathrm{RMSE}
  &= \sqrt{\frac{1}{n}\sum_{k=1}^{n}\varepsilon_k^2},
     \qquad
     \mathrm{MAE} = \frac{1}{n}\sum_{k=1}^{n}|\varepsilon_k|,\\
\mathrm{WAPE}
  &= 100\,\frac{\sum_{k=1}^{n}|\varepsilon_k|}
                  {\sum_{k=1}^{n}|y_k|},\\
\mathrm{MAPE}
  &= \frac{100}{|\mathcal{I}_{+}|}
     \sum_{k\in\mathcal{I}_{+}}\frac{|\varepsilon_k|}{|y_k|},\\
\mathrm{P95AE}
  &= \operatorname{quantile}_{0.95}
     \bigl(|\varepsilon_1|,\ldots,|\varepsilon_n|\bigr).
\end{align*}
The operator \(\operatorname{quantile}_{0.95}\) gives the sample 95th
percentile. WAPE is recorded as missing when
\(\sum_{k=1}^{n}|y_k|\leq10^{-12}\), and MAPE is recorded as missing
when \(\mathcal{I}_{+}\) is empty. RMSE, MAE, and P95AE have the same
units as the forecast target. WAPE and MAPE are percentages.

\begin{table}[H]
\centering
\begin{minipage}{\linewidth}
\centering
\caption{Complete macro-averaged metrics for the Volve
fixed-strength setting.}
\label{tab:appendix-a-volve-fixed}

{\PaperTableSetup
\setlength{\tabcolsep}{3pt}
\renewcommand{\arraystretch}{1.15}

\begin{tabular*}{\linewidth}
{@{\extracolsep{\fill}}cllccccc@{}}
\toprule
\PaperTableHead{Horizon\\(days)} & \PaperTableHead{Model} &
\PaperTableHead{Output} & \PaperTableHead{RMSE} &
\PaperTableHead{MAE} & \PaperTableHead{WAPE\\(\%)} &
\PaperTableHead{MAPE\\(\%)} & \PaperTableHead{P95AE} \\
\midrule
\multirow{6}{*}{1}
& \multirow{2}{*}{Transformer} & Baseline forecast & 35.197 & 18.955 & 11.67 & 20.03 & 55.834 \\
& & Residual KF & 32.126 & 12.944 & 7.63 & 16.11 & 49.330 \\
& \multirow{2}{*}{LSTM} & Baseline forecast & 36.570 & 20.384 & 12.62 & 22.34 & 54.543 \\
& & Residual KF & 32.548 & 14.468 & 8.87 & 18.00 & 46.315 \\
& \multirow{2}{*}{XGBoost} & Baseline forecast & 44.983 & 31.579 & 14.15 & 25.53 & 67.105 \\
& & Residual KF & 34.325 & 14.769 & 8.87 & 20.30 & 53.205 \\
\midrule[0.3pt]
\multirow{6}{*}{7}
& \multirow{2}{*}{Transformer} & Baseline forecast & 71.307 & 54.158 & 34.67 & 317.09 & 126.995 \\
& & Residual KF & 65.941 & 45.728 & 30.51 & 324.74 & 125.161 \\
& \multirow{2}{*}{LSTM} & Baseline forecast & 55.442 & 36.810 & 23.72 & 66.01 & 108.480 \\
& & Residual KF & 50.098 & 30.578 & 20.20 & 66.75 & 100.757 \\
& \multirow{2}{*}{XGBoost} & Baseline forecast & 72.373 & 54.955 & 34.12 & 265.03 & 129.010 \\
& & Residual KF & 61.659 & 39.570 & 26.75 & 251.96 & 117.230 \\
\midrule[0.3pt]
\multirow{6}{*}{14}
& \multirow{2}{*}{Transformer} & Baseline forecast & 80.342 & 66.181 & 45.42 & 162.13 & 136.073 \\
& & Residual KF & 75.874 & 59.956 & 41.56 & 170.32 & 138.035 \\
& \multirow{2}{*}{LSTM} & Baseline forecast & 76.656 & 54.914 & 35.98 & 40.12 & 140.926 \\
& & Residual KF & 73.355 & 51.625 & 34.72 & 41.91 & 141.535 \\
& \multirow{2}{*}{XGBoost} & Baseline forecast & 122.280 & 103.016 & 46.69 & 86.69 & 190.775 \\
& & Residual KF & 85.135 & 59.959 & 37.75 & 130.28 & 171.946 \\
\bottomrule
\end{tabular*}
}

\PaperTableNote{
RMSE, MAE, and P95AE are in $\mathrm{m^3/day}$.
Each metric was calculated within each of the
20 well--seed units and then averaged with equal
weights.
The baseline forecasts correspond to identity
correction under the same operating constraints.
Residual KF used fixed correction strength
($w_t=1$).
}
\end{minipage}
\end{table}

\subsection{Volve input variables and source fields}

\begin{table}[H]
\centering
\begin{minipage}{\linewidth}
\centering
\caption{Source fields and derivation of the nine Volve input channels.}
\label{tab:appendix-a-volve-fields}

{\PaperTableSetup
\setlength{\tabcolsep}{5pt}
\renewcommand{\arraystretch}{1.15}

\begin{tabular*}{0.85\linewidth}
{@{\extracolsep{\fill}}ll@{}}
\toprule
\PaperTableHead{Input variable} & \PaperTableHead{Source field or derivation} \\
\midrule
Daily on-stream duration (hours) & \texttt{ON\_STREAM\_HRS} \\
Tubing differential pressure     & \texttt{AVG\_DP\_TUBING} \\
Wellhead pressure                & \texttt{AVG\_WHP\_P} \\
Choke differential pressure      & \texttt{DP\_CHOKE\_SIZE} \\
Choke opening                    & \texttt{AVG\_CHOKE\_SIZE\_P} \\
Downhole pressure                & \texttt{AVG\_DOWNHOLE\_PRESSURE} \\
Downhole temperature             & \texttt{AVG\_DOWNHOLE\_TEMPERATURE} \\
Historical daily oil production  & \texttt{BORE\_OIL\_VOL} \\
Operating state                  &  \texttt{ON\_STREAM\_HRS} \\
\bottomrule
\end{tabular*}
}

\end{minipage}
\end{table}

\section{Sensitivity analysis using raw active power
as the evaluation target}
\label{app:raw-wind-power}
\setcounter{table}{0}

The primary wind-power evaluation used SCADA
active-power measurements clipped to $[0,2300]$ kW
as the scoring target.
To assess sensitivity to this choice, the archived
March 2016 forecasts for turbines T01, T11, and T21
were rescored against the original SCADA measurements,
matched by turbine and target timestamp.
All 54 evaluation units retained the original
forecast values and scored samples, with model
parameters, residual feedback, correction strengths,
and forecast bounds unchanged.
Among the 13,389 distinct turbine--timestamp
observations, 1,876 were below 0 kW and 70 exceeded
2300 kW.

Table~\ref{tab:raw-wind-power} reports macro-averaged
MAE and RMSE under the raw scoring target.
Adaptive correction reduced both metrics in five
of the six model--horizon combinations, with the
remaining 1-h XGBoost combination retaining identity
correction.
Across all six combinations, the unweighted mean
relative reductions were 8.23\% for MAE and 1.87\%
for RMSE, compared with 8.31\% and 1.80\%,
respectively, under the clipped target.

Since all archived forecasts lie within
$[0,2300]$ kW, scoring against an out-of-range raw
observation adds the same absolute error to each
forecast for that observation.
Consequently, the absolute MAE reduction remains
unchanged, while the relative reduction varies
with the baseline MAE.
RMSE remains sensitive to the scoring target
because individual errors are squared before
aggregation.
The main accuracy findings are therefore largely
insensitive to the choice of scoring target.

\begin{table}[H]
\centering
\begin{minipage}{\linewidth}
\centering
\caption{Wind-power forecast errors scored against raw
SCADA active-power measurements.}
\label{tab:raw-wind-power}

{\PaperTableSetup
\setlength{\tabcolsep}{3pt}
\renewcommand{\arraystretch}{1.15}

\begin{tabular*}{\linewidth}
{@{\extracolsep{\fill}}lccccccc@{}}
\toprule
\multirow{2}{*}[-2.5pt]{\PaperTableHead{Forecaster}} &
\multirow{2}{*}[-2.5pt]{\PaperTableHead{Horizon}} &
\multicolumn{3}{c}{\PaperTableHead{MAE (kW)}} &
\multicolumn{3}{c@{}}{\PaperTableHead{RMSE (kW)}} \\
\cmidrule(lr){3-5}\cmidrule(l){6-8}
& & \PaperTableHead{Baseline} & \PaperTableHead{Fixed} & \PaperTableHead{Adaptive}
  & \PaperTableHead{Baseline} & \PaperTableHead{Fixed} & \PaperTableHead{Adaptive} \\
\midrule
\multirow{2}{*}{Transformer} & 10 min & 120.165 & 102.346 & 103.118
                     & 181.162 & 174.469 & 174.368 \\
& 1 h    & 224.595 & 203.989 & 205.879
                     & 336.280 & 336.607 & 327.966 \\
\midrule[0.3pt]
\multirow{2}{*}{LSTM} & 10 min & 118.996 & 101.091 & 102.171
                     & 178.597 & 174.998 & 173.390 \\
& 1 h    & 219.458 & 201.462 & 201.892
                     & 326.689 & 319.616 & 320.474 \\
\midrule[0.3pt]
\multirow{2}{*}{XGBoost} & 10 min & 107.522 & 101.547 & 102.451
                     & 173.370 & 174.349 & 173.072 \\
& 1 h    & 241.005 & 241.005 & 241.005
                     & 328.923 & 328.923 & 328.923 \\
\bottomrule
\end{tabular*}
}
\PaperTableNote{Each value is the unweighted mean across nine
turbine--seed units. Fixed and Adaptive denote the fixed-strength
and adaptive-strength settings used in the main wind-power
evaluation. Both settings use identity correction for the
1-hour XGBoost forecasts.}
\end{minipage}
\end{table}

\section*{Declaration of generative AI use}
During the preparation of this work, the authors used generative AI tools to improve the readability and language. After using these services, the authors reviewed and edited the content as needed. The authors take full responsibility for the content of the published article.

\section*{CRediT authorship contribution statement}

\textbf{Jiaqi Bian}: Conceptualization, Methodology, Software, Formal analysis, Data curation, Writing -- original draft.
\textbf{Jian Zou}: Conceptualization, Methodology, Formal analysis, Supervision, Writing -- review \& editing.
\textbf{Yanjiaxin Ding}: Software, Investigation, Validation.
\textbf{Tao Zhang}: Conceptualization, Validation, Supervision, Funding acquisition.
\textbf{Jiahe Hu}: Formal analysis, Data curation, Validation.
\textbf{Xiao Li}: Data curation, Validation, Visualization.

\section*{Declaration of competing interest}

The authors declare that they have no known competing financial interests or personal relationships that could have appeared to influence the work reported in this paper.

\section*{Data and code availability}

The source code, configurations, and experimental results are publicly
available on GitHub at
\url{https://github.com/OilPredictorBjq/CRSC-Causal-Residual-State-Correction}.
The repository also provides links to the original Volve and
Hill of Towie datasets.
Software version~1.0.1 is archived on Zenodo at
\url{https://doi.org/10.5281/zenodo.25597595}.
Machine-readable results are provided as supplementary data.

\section*{Acknowledgment}
This work was supported by the National Natural Science Foundation of China (grant number 62373066).

\bibliographystyle{elsarticle-num}
\bibliography{CRSC-refs}

@article{wang2025ultrashort,
  title   = {Ultra-short-term wind power forecasting jointly driven by anomaly detection, clustering and graph convolutional recurrent neural networks},
  author  = {Wang, Jianzhou and Kou, Menggang and Li, Runze and Qian, Yuansheng and Li, Zhiwu},
  journal = {Advanced Engineering Informatics},
  volume  = {65},
  pages   = {103137},
  year    = {2025}
}

@article{wen2026environment,
  title   = {Environment-invariant causal representation learning for industrial multivariate time series forecasting},
  author  = {Wen, Guoquan and Min, Chao and Ren, Dayuan  and Gou, Liangjie},
  journal = {Advanced Engineering Informatics},
  volume  = {74},
  pages   = {104731},
  year    = {2026}
}

@article{gama2014survey,
  title   = {A survey on concept drift adaptation},
  author  = {Gama, Jo{\~a}o and {\v{Z}}liobait{\.e}, Indr{\.e}  and Bifet, Albert and Pechenizkiy, Mykola and Bouchachia, Abdelhamid},
  journal = {ACM Computing Surveys},
  volume  = {46},
  number  = {4},
  articleno = {44},
  pages   = {1--37},
  year    = {2014}
}

@article{vannitsem2021statistical,
  title={Statistical postprocessing for weather forecasts: Review, challenges, and avenues in a big data world},
  author={Vannitsem, St{\'e}phane and Bremnes, John Bj{\o}rnar and Demaeyer, Jonathan and Evans, Gavin R and Flowerdew, Jonathan and Hemri, Stephan and Lerch, Sebastian and Roberts, Nigel and Theis, Susanne and Atencia, Aitor and others},
  journal={Bulletin of the American Meteorological Society},
  volume={102},
  number={3},
  pages={E681--E699},
  year={2021}
}

@article{de2024adaptive,
  title={Adaptive probabilistic forecasting of electricity (net-) load},
  author={de Vilmarest, Joseph and Browell, Jethro and Fasiolo, Matteo and Goude, Yannig and Wintenberger, Olivier},
  journal={IEEE Transactions on Power Systems},
  volume={39},
  number={2},
  pages={4154--4163},
  year={2024},
  publisher={IEEE}
}

@article{wang2026causal,
  title={Causal-driven lightweight online learner: concept drift-adaptive probabilistic forecasting for non-stationary wind speed},
  author={Wang, Jujie and Wu, Xiawei and He, Maolin and He, Xuecheng},
  journal={Applied Energy},
  volume={426},
  pages={128754},
  year={2026},
  publisher={Elsevier}
}

@article{yang2026look,
  title={Look Back, Correct Forward: Error Feedback Calibration for Time Series Forecasting},
  author={Yang, Haonan and He, Yulin and Li, Zhuo and Zhao, Jing and Tan, Huibin},
  journal={arXiv preprint arXiv:2610.22872},
  year={2026}
}

@inproceedings{zhao2025proactive,
  title     = {Proactive Model Adaptation Against Concept Drift for Online Time Series Forecasting},
  author    = {Zhao, Lifan and Shen, Yanyan},
  booktitle = {Proceedings of the 31st ACM SIGKDD Conference on Knowledge Discovery  and Data Mining},
  pages     = {2020--2031},
  year      = {2025},
  publisher = {ACM}
}

@inproceedings{li2026beyond,
  title={Beyond Uniform Updates: Drift Pattern Aware Online Time Series Forecasting Under Delayed Feedback},
  author={Li, Xingwang and Teng, Fei and Zhou, Cong and Duan, Qiang},
  booktitle={Proceedings of the Thirty-Fifth International Joint Conference on Artificial Intelligence},
  pages={4518--4526},
  year={2026},
  organization={International Joint Conferences on Artificial Intelligence Organization}
}

@article{wang2026adapting,
  title={Adapting to drift: Weather-pattern experts for short-term photovoltaic power forecasting},
  author={Wang, Wentao and Lu, Haiyan and Ubaid, Ayesha and Yang, Fanyi and Yu, Runyao and Wang, Jianzhou},
  journal={Advanced Engineering Informatics},
  volume={74},
  pages={104781},
  year={2026},
  publisher={Elsevier}
}

@article{cao2022hydrocarbon,
  author = {Cao, Chong and Jia, Pin and Cheng, Linsong and Jin, Qingshuang and Qi, Songchao},
  title = {{A review on application of data-driven models in hydrocarbon production forecast}},
  year = {2022},
  journal = {Journal of Petroleum Science and Engineering},
  volume = {212},
  pages = {110296},
}

@article{terren2026renewable,
  author = {Terrén-Serrano, Guillermo and Deshmukh, Ranjit and Martínez-Ramón, Manel},
  title = {{Probabilistic day-ahead forecasting of system-level renewable energy and electricity demand}},
  year = {2026},
  journal = {Nature Communications},
  volume = {17},
  number = {1},
  pages = {3307}
}

@inproceedings{joulani2013delayed,
  author = {Joulani, Pooria and György, András and Szepesvári, Csaba},
  title = {{Online Learning under Delayed Feedback}},
  booktitle = {Proceedings of the 30th International Conference on Machine Learning},
  series = {Proceedings of Machine Learning Research},
  volume = {28},
  number = {3},
  pages = {1453--1461},
  year = {2013}
}

@article{hochreiter1997lstm,
  author = {Hochreiter, Sepp and Schmidhuber, Jürgen},
  title = {{Long Short-Term Memory}},
  year = {1997},
  journal = {Neural Computation},
  volume = {9},
  number = {8},
  pages = {1735--1780}
}

@inproceedings{vaswani2017attention,
  author = {Vaswani, Ashish and Shazeer, Noam and Parmar, Niki and Uszkoreit, Jakob and Jones, Llion and Gomez, Aidan N. and Kaiser, Lukasz and Polosukhin, Illia},
  title = {{Attention Is All You Need}},
  year = {2017},
  booktitle = {Advances in Neural Information Processing Systems},
  volume = {30},
  pages = {5998--6008}
}

@inproceedings{chen2016xgboost,
  author = {Chen, Tianqi and Guestrin, Carlos},
  title = {{XGBoost: A Scalable Tree Boosting System}},
  year = {2016},
  booktitle = {Proceedings of the 22nd ACM SIGKDD International Conference on Knowledge Discovery and Data Mining},
  pages = {785--794}
}

@article{oikonomou2025industrial,
  author = {Oikonomou, Dimitrios and Leontaris, Lampros and Dimitriou, Nikolaos and Tzovaras, Dimitrios},
  title = {{Time-Series Forecasting in Industrial Environments: A Performance Study and a Novel Late Fusion Framework}},
  year = {2025},
  journal = {IEEE Sensors Journal},
  volume = {25},
  number = {4},
  pages = {7681--7697}
}

@article{zheng2026tkan,
  author = {Zheng, Mengze and Zhang, Tao and Cao, Jing and Chen, Zhong and Zou, Jian},
  title = {{Oil production forecasting using temporal Kolmogorov–Arnold networks}},
  year = {2026},
  journal = {Computers \& Chemical Engineering},
  volume = {205},
  pages = {109483}
}

@article{yang2026sigkan,
  author = {Yang, Zhidan and Zhang, Chaoran and Bian, Jiaqi and Zou, Jian and Chen, Zhong},
  title = {{Oil Production Forecasting Under Asymmetric Temporal Dynamics Using Signature-Weighted Kolmogorov–Arnold Network}},
  year = {2026},
  journal = {Symmetry},
  volume = {18},
  number = {5},
  pages = {818}
}

@article{kalman1960,
  author = {Kalman, R. E.},
  title = {{A New Approach to Linear Filtering and Prediction Problems}},
  year = {1960},
  journal = {Journal of Basic Engineering},
  volume = {82},
  number = {1},
  pages = {35--45}
}

@article{dellemonache2011kalman,
  author = {Delle Monache, Luca and Nipen, Thomas and Liu, Yubao and Roux, Gregory and Stull, Roland},
  title = {{Kalman Filter and Analog Schemes to Postprocess Numerical Weather Predictions}},
  year = {2011},
  journal = {Monthly Weather Review},
  volume = {139},
  number = {11},
  pages = {3554--3570}
}

@article{shen2015water,
  author = {Shen, Jhih-Cyuan and Chang, Che-Hao and Wu, Shiang-Jen and Hsu, Chih-Tsung and Lien, Ho-Cheng},
  title = {{Real-time correction of water stage forecast using combination of forecasted errors by time series models and Kalman filter method}},
  year = {2015},
  journal = {Stochastic Environmental Research and Risk Assessment},
  volume = {29},
  number = {7},
  pages = {1903--1920}
}

@article{inoue2024temperature,
  author = {INOUE, Takuya and SEKIYAMA, Tsuyoshi Thomas and KUDO, Atsushi},
  title = {{Development of a Temperature Prediction Method Combining Deep Neural Networks and a Kalman Filter}},
  year = {2024},
  journal = {Journal of the Meteorological Society of Japan. Ser. II},
  volume = {102},
  number = {4},
  pages = {415--427}
}

@article{zhang2026enkf,
  author = {Zhang, Zhengxin and Hou, Lei and Sun, Qian and Sheng, Mao and Zhang, Fengshou and Jiang, Tingxue and Bian, Xiaobing and Luo, Jiangfeng},
  title = {{Ensemble Kalman filter-driven adaptive modeling for real-time fracturing pressure forecasting}},
  year = {2026},
  journal = {Engineering Applications of Artificial Intelligence},
  volume = {172},
  pages = {114318}
}

@article{zhu2025wind,
  author = {Zhu, Yingqin and Liu, Yue and Wang, Nan and Zhang, ZhaoZhao and Li, YuanQiang},
  title = {{Real-time Error Compensation Transfer Learning with Echo State Networks for Enhanced Wind Power Prediction}},
  year = {2025},
  journal = {Applied Energy},
  volume = {379},
  pages = {124893}
}

@article{ilhan2024residual,
  author = {Ilhan, Emirhan and Koc, Ahmet B. and Kozat, Suleyman S.},
  title = {{Exploiting residual errors in nonlinear online prediction}},
  year = {2024},
  journal = {Machine Learning},
  volume = {113},
  number = {9},
  pages = {6065--6091}
}

@article{cao2026windonline,
  author = {Cao, Chaojin and He, Yaoyao and Zhou, Yue},
  title = {{Probabilistic multi-step prediction of wind power based on online feature extraction and parallel output network structure}},
  year = {2026},
  journal = {Engineering Applications of Artificial Intelligence},
  volume = {181},
  pages = {115298}
}

@article{kim2025tafas,
  author = {Kim, HyunGi and Kim, Siwon and Mok, Jisoo and Yoon, Sungroh},
  title = {{Battling the Non-stationarity in Time Series Forecasting via Test-time Adaptation}},
  year = {2025},
  journal = {Proceedings of the AAAI Conference on Artificial Intelligence},
  volume = {39},
  number = {17},
  pages = {17868--17876}
}

@inproceedings{lee2025elf,
  author = {Lee, Thomas L. and Toner, William and Singh, Rajkarn and Joosen, Artjom and Asenov, Martin},
  title = {{Lightweight Online Adaption for Time Series Foundation Model Forecasts}},
  booktitle = {Proceedings of the 42nd International Conference on Machine Learning},
  series = {Proceedings of Machine Learning Research},
  volume = {267},
  pages = {33736--33764},
  year = {2025}
}

@inproceedings{liang2026delta,
  author = {Liang, D. and Li, Q. and Wang, Y. and Chen, J. and Zhang, H. and Cui, X. and Wang, Q. and Li, S.},
  title = {{The Forecast After the Forecast: A Post-Processing Shift in Time Series}},
  booktitle = {International Conference on Learning Representations},
  year = {2026}
}

@article{chang2023physics,
  author = {Chang, Ji and Zhang, Dongwei and Li, Yuling and Lv, Wenjun and Xiao, Yitian},
  title = {{Physics-constrained sequence learning with attention mechanism for multi-horizon production forecasting}},
  year = {2023},
  journal = {Geoenergy Science and Engineering},
  volume = {231},
  pages = {212388}
}

@article{gao2025physics,
  author = {Gao, Jiaxin and Cheng, Yuanqi and Zhang, Dongxiao and Chen, Yuntian},
  title = {{Physics-constrained wind power forecasting aligned with probability distributions for noise-resilient deep learning}},
  year = {2025},
  journal = {Applied Energy},
  volume = {383},
  pages = {125295}
}

@article{gijon2026physics,
  author = {Gijón, Alfonso and Pujana-Goitia, Ainhoa and Perea, Eugenio and Molina-Solana, Miguel and Gómez-Romero, Juan},
  title = {{Prediction of wind turbines power with physics-informed neural networks and evidential uncertainty quantification}},
  year = {2026},
  journal = {Engineering Applications of Artificial Intelligence},
  volume = {164},
  pages = {113331}
}

@book{durbin2012state,
  author = {Durbin, James and Koopman, Siem Jan},
  title = {{Time Series Analysis by State Space Methods}},
  year = {2012},
  publisher = {Oxford University Press},
  edition = {2}
}

@book{boyd2004convex,
  author = {Boyd, Stephen and Vandenberghe, Lieven},
  title = {{Convex Optimization}},
  year = {2004},
  publisher = {Cambridge University Press}
}

@misc{equinor2018volve,
  author = {{Equinor}},
  title = {{Volve field data set}},
  year = {2018},
  publisher = {Equinor},
  url = {https://www.equinor.com/energy/volve-data-sharing},
  note = {Dataset}
}

@dataset{clerc2025hill,
  author       = {Clerc, Alex and  Lingkan, Elizabeth},
  title        = {Hill of Towie wind farm open dataset},
  month        = mar,
  year         = 2025,
  publisher    = {Zenodo},
  version      = {1.0.0},
  doi          = {10.5281/zenodo.14870023},
  url          = {https://doi.org/10.5281/zenodo.14870023},
}

@article{ljung1978test,
  author = {Ljung, G. M. and Box, G. E. P.},
  title = {{On a measure of lack of fit in time series models}},
  year = {1978},
  journal = {Biometrika},
  volume = {65},
  number = {2},
  pages = {297--303}
}

@incollection{politis1992circular,
  author    = {Politis, Dimitris N. and Romano, Joseph P.},
  title     = {A Circular Block-Resampling Procedure
               for Stationary Data},
  booktitle = {Exploring the Limits of Bootstrap},
  editor    = {LePage, Raoul and Billard, Lynne},
  publisher = {John Wiley},
  year      = {1992},
  pages     = {263--270}
}

@book{simon2006optimal,
  title={Optimal state estimation: Kalman, H infinity, and nonlinear approaches},
  author={Simon, Dan},
  year={2006},
  publisher={John Wiley \& Sons}
}

@book{hyndman2021forecasting,
  title     = {Forecasting: Principles and Practice},
  author    = {Hyndman, Rob J. and
               Athanasopoulos, George},
  edition   = {3rd},
  publisher = {OTexts},
  address   = {Melbourne, Australia},
  year      = {2021}
}

@book{cesa2006prediction,
  title={Prediction, learning, and games},
  author={Cesa-Bianchi, Nicolo and Lugosi, G{\'a}bor and others},
  volume={1},
  number={1.1},
  year={2006},
  publisher={Cambridge university press, Cambridge}
}

\end{document}